\documentclass[conference,letterpaper]{IEEEtran}
\usepackage[T1]{fontenc}
\usepackage{mathptmx}
\usepackage{amsmath,amssymb,bm}
\usepackage{graphicx,booktabs,tabularx,ragged2e,capt-of}
\usepackage{microtype}
\usepackage{xcolor}
\usepackage[numbers,sort&compress]{natbib}

\usepackage[bookmarksnumbered=true,hidelinks]{hyperref}
\hypersetup{
  pdftitle={PianoSpline: Hardware-Grounded Receding-Horizon Spline Optimization for Bimanual Piano Playing with Dexterous Hands},
  pdfauthor={Jianwei Zhang, Lixin Xu, Ke Zhang, Wenguang Wang},
  pdfsubject={Robotics},
  pdfkeywords={bimanual manipulation, dexterous hands, trajectory optimization, robotic piano playing}
}

\definecolor{headerink}{HTML}{455564}
\definecolor{headerline}{HTML}{CCD4DA}
\makeatletter
\def\ps@piano{%
  \def\@oddfoot{}\def\@evenfoot{}%
  \def\@oddhead{\raisebox{-1.5pt}[0pt][0pt]{\vbox{\hbox to\textwidth{%
      \includegraphics[trim=44bp 43bp 43bp 43bp,clip,width=60pt]{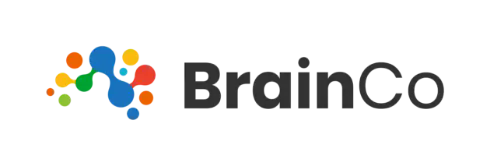}%
      \hfil\raisebox{2pt}{\sffamily\footnotesize\color{headerink}PianoSpline\quad
        \textcolor{headerline}{\vrule width .5pt height 6pt depth 1pt}\quad\thepage}}%
      \vskip 4pt\color{headerline}\hrule height .35pt}}}%
  \let\@evenhead\@oddhead}
\let\ps@IEEEtitlepagestyle\ps@piano
\makeatother
\newcolumntype{L}[1]{>{\raggedright\arraybackslash}p{#1}}
\newcolumntype{Y}{>{\RaggedRight\arraybackslash}X}
\definecolor{projectink}{HTML}{2B5070}
\makeatletter
\newcommand{\figuretop}{\phantomsection\let\piano@figuretarget\@currentHref}
\newcommand{\figurelink}{\let\@currentHref\piano@figuretarget}
\makeatother
\newcommand{\contact}[1]{\href{mailto:#1}{\sffamily\footnotesize #1}}
\begin{document}

\title{\fontsize{20}{23}\selectfont PianoSpline: Hardware-Grounded Receding-Horizon Spline\\
Optimization for Bimanual Piano Playing with Dexterous Hands}
\author{\IEEEauthorblockN{Jianwei Zhang\qquad Lixin Xu\qquad Ke Zhang\qquad Wenguang Wang\textsuperscript{*}}
\IEEEauthorblockA{\small BrainCo\\
\contact{jianwei.zhang@brainco.cn}\qquad
\contact{wenguang.wang@brainco.cn}\quad
{\footnotesize\textsuperscript{*}Corresponding author}\\
{\small\sffamily\color{projectink}\textbf{Performance demo}\enspace\urlstyle{same}\url{https://braincotech.github.io/pianospline/}}}}

\makeatletter
\twocolumn[{%
\begin{@twocolumnfalse}
\def\@IEEEauthorblockconfadjspace{-1.17em}
\vspace*{-11pt}
\maketitle
\vspace{-1.0em}
\centering
\figuretop
\includegraphics[width=\textwidth]{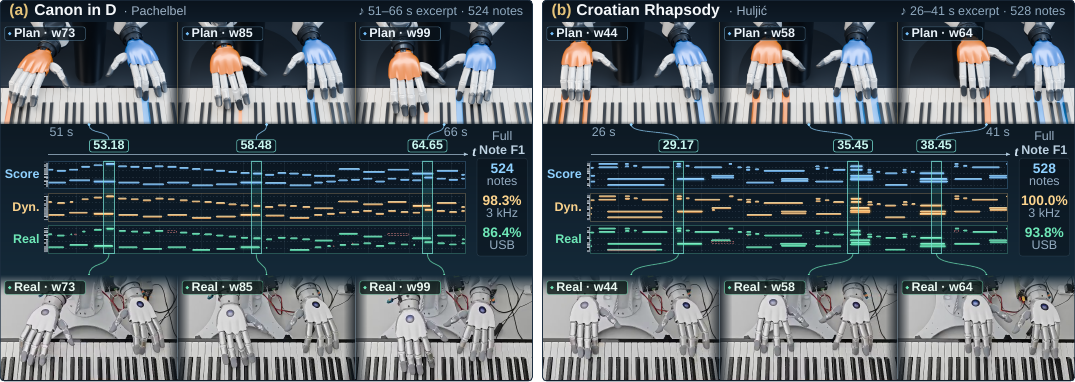}
\captionof{figure}{Bimanual performance of (a) \emph{Canon in D} and (b) \emph{Croatian Rhapsody}. Vertical bands align planned poses (top) and hardware frames (bottom) with the score, simulation, and USB-MIDI timelines. $w$ indexes windows. Dashed boxes mark misses and pale red bars mark extra notes. The right column reports target counts and full-piece F1 in simulation and on hardware.}\figurelink\label{fig:1}
\vspace{-0.28em}
\end{@twocolumnfalse}
}]
\makeatother

\begin{abstract}
In polyphonic piano playing, a robot must often move toward the next chord while holding notes from the previous one. A shift of just a few millimeters can release a sustained key or trigger a neighboring one. We present \textbf{PianoSpline}, a hardware-grounded receding-horizon spline optimizer for bimanual piano playing. PianoSpline uses score events to define overlapping windows and jointly optimizes keystrokes and transitions within each window. Carrying joint states and contact histories across windows preserves sustained notes. When a transition proves infeasible, the solver can start the motion earlier by reopening a previous window or revise the local fingering. Projecting cubic B-spline control points onto a convex set enforces hardware joint position limits along the continuous nominal trajectory. With a single solver configuration, PianoSpline planned ten complete pieces comprising 3,895 notes. All ten trajectories passed the 60\,Hz kinematic audit. On three pieces, PianoSpline reduced extra notes in simulation from 455 to 6 relative to a keyframe interpolation baseline. A 56-DOF robot played all ten pieces in open loop on an 88-key digital piano. Weighting each piece by its number of target notes, we obtained a mean note-level F1 of 99.59\% in nominal dynamics simulation and 89.45\% on hardware.
\end{abstract}

\begingroup\linespread{0.95}\selectfont
\section{Introduction}\label{sec:I}

Consider a chord in which one finger must hold a white key while another reaches for a black key. Moving the wrist helps the reaching finger but also shifts the finger holding the note. Moving too late can demand more acceleration than the shoulder can deliver. Moving too early can release the held key or brush its neighbor. Planning a strike therefore begins while the preceding chord is still sounding.

Our platform couples two 7-DOF arms to two 21-DOF dexterous hands at an 88-key digital piano (Fig.~\ref{fig:1}). Solving inverse kinematics (IK) at successive onsets determines where the fingers should land. Interpolating between these poses can still drive an idle finger into a key or take the wrist beyond a coupled joint limit.

\looseness=-1 Many arm and hand motions can realize the same score. We draw on human piano technique to choose among them. For a run of nearby notes, we favor an arched hand and a steady palm so that the fingers articulate the passage. For a leap, we allow the arm to carry the hand along the keyboard. Both motions must accommodate fingers that are still holding keys.

We introduce \textbf{PianoSpline} (Fig.~\ref{fig:2}), an offline trajectory optimizer that uses the timing of the score to decide how far ahead to plan and when to revisit an earlier motion.

\begin{figure*}[!t]
\centering
\figuretop
\includegraphics[width=\textwidth]{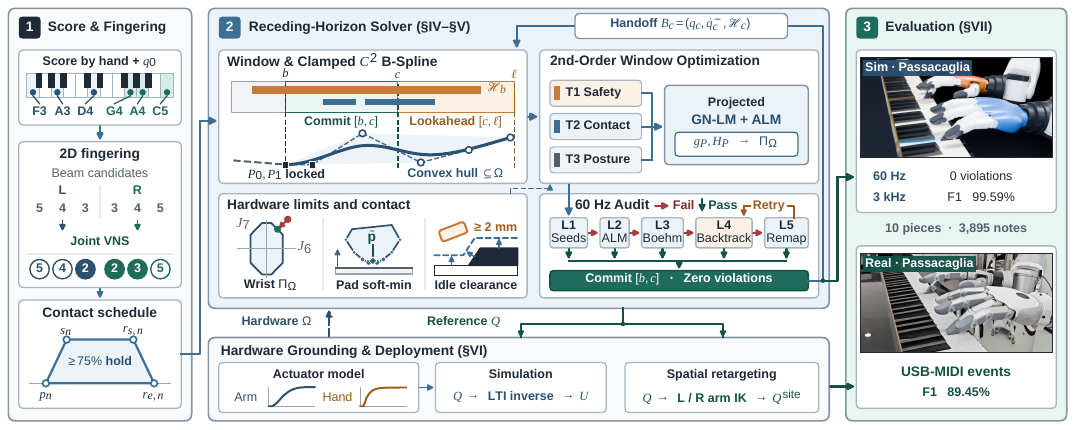}
\caption{From score to bimanual motion. Filled circles in the left column mark finger assignments revised by the bimanual search. The solver optimizes through the lookahead frame $\ell$ and commits through $c$, carrying the joint state and sustained contacts into the next window. The nominal trajectory is the input to inverse filtering in simulation and to per-arm registration and IK at deployment. The insets show normalized actuator step responses. The right column reports kinematic violations and mean F1 across the ten pieces, weighted by the number of target notes in each piece.}\figurelink\label{fig:2}
\end{figure*}

\begin{itemize}[\setlength{\itemsep}{1pt}\setlength{\topsep}{1pt}\setlength{\parsep}{0pt}]

\item \textbf{Fingering informed by motion.} We search over both hands using the robot's reach, fingertip geometry, and wrist limits. When the resulting schedule leaves too little room for a transition, the trajectory solver can revise the fingering of the affected passage while preserving the surrounding assignments.

\item \textbf{Receding-horizon optimization across sustained contacts.} We optimize arm and finger motion together with cubic B-splines. Control-point projection enforces joint position limits between samples. Each window inherits the joint state and the history of held keys. Backtracking lets a difficult transition begin in the preceding window.

\item \textbf{Planning for hardware execution.} We translate measured wrist and thumb limits into constraints on the spline and reserve clearance for alignment at the piano. Independent registration of each arm lets us adjust the palm paths to the keyboard while preserving finger motion and score timing.

\end{itemize}\par\endgroup

\section{Related Work}\label{sec:II}

\textbf{Robotic piano playing with dexterous hands.} Passive hand compliance can simplify robotic piano playing~\cite{hughes2018piano}. In simulation, RoboPianist compared bimanual reinforcement learning (RL) with predictive sampling for model predictive control (MPC)~\cite{zakka}. Training data range from videos of pianists~\cite{qian2024pianomime} and motion capture~\cite{wang} to large bimanual datasets such as RP1M~\cite{zhao}. Recent work explores score-conditioned control through distillation and flow matching~\cite{chen}, diffusion policies~\cite{huang2025pandora}, and expressive control of keystroke dynamics~\cite{kim2026cantabile}. On physical robots, Zeulner et al.~\cite{zeulner2025real}, HandelBot~\cite{xie}, and GAP~\cite{chen2026gap} combined pretrained policies with online adaptation or tactile fine-tuning. Wang et al.~\cite{wang2025iros} combined hierarchical trajectory planning with online MPC.

For both RL and imitation learning, transfer to hardware requires control of finger clearance between strikes. A reward based on note events provides little guidance about how an idle finger should pass a neighboring key. Likewise, a demonstration of a chord may require a different wrist pose on a robot with wider fingers. Qiu et al.~\cite{qiu2026apr} used adversarial posture regularization to encourage human-like hand shapes. We use a prior learned from pianists to guide hand shape and model the clearances and coupled joint limits of the robot explicitly.

\textbf{Contact-rich trajectory optimization, augmented Lagrangians, and spline planning.} Planning through contact draws on physics-based simulation~\cite{todorov2012mujoco}, sequential convex optimization~\cite{schulman}, and local smoothing of quasidynamic models~\cite{pang2023contact}. Constrained nonlinear least squares can become ill-conditioned when penalty weights grow too large. Active-set projected Newton methods~\cite{bertsekas1982projected} and augmented Lagrangian methods~\cite{rockafellar1976augmented,nocedal2006numerical} can enforce constraints without excessive penalties. Solvers such as ALTRO~\cite{howell2019altro} use related ideas. For continuous-time representations, B-splines support local knot insertion that preserves curve shape~\cite{boehm}. Their convex hull property guarantees that a curve stays within a convex safe set~\cite{marcucci2023gcs}. Energy-based priors learned from observations can provide smooth biomechanical posture costs~\cite{diwan}. PianoSpline inserts knots near contact violations and projects the control points onto the set of admissible joint positions.

\textbf{Robot-specific fingering.} A fingering comfortable for a pianist may place a robotic fingertip in a gap narrower than the finger itself. RP1M~\cite{zhao} uses optimal transport to assign fingers to keys. We account for fingertip width, coupled wrist motion, and the space occupied by the opposite hand during the search. The trajectory optimizer can request a different assignment when the planar model overlooks a conflict in three dimensions.

\section{Problem Formulation and System Overview}\label{sec:III}

A score specifies which keys must sound and when. The robot must choose where to place its hands, how to move between chords, and how to maintain contacts that outlast a hand shift. We plan these motions in a nominal keyboard frame and register the piano separately for each arm at deployment.

\subsection{Planning Problem}\label{sec:III-A}

We define the state in joint space as $q(t) \in \mathbb{R}^{56}$ by concatenating the configurations of two 7-DOF arms and two 21-DOF hands. The inputs are a polyphonic MIDI score $\mathcal{N} = \{(\kappa_n, t_n^{\mathrm{on}}, t_n^{\mathrm{off}}, h_n)\}$ with hand assignments and a neutral starting configuration $q_0 \in \mathbb{R}^{56}$ above the keyboard. Here $\kappa_n \in \{0,\dots,87\}$ identifies the target key, $[t_n^{\mathrm{on}}, t_n^{\mathrm{off}}]$ specifies the note interval, and $h_n \in \{L, R\}$ assigns the note to a hand. We index control frames by $k$, set $q_k=q(k/60)$, and denote the final frame by $T$.

The planner assigns each note a finger $f_n \in \{0,\ldots,4\}$, indexed from thumb to little finger, and schedules approach, strike, sustain, and release at 60\,Hz. Figures use the piano convention $f_n+1$. We seek a trajectory $q(t)$ in the convex set of hardware position limits $\Omega\subset\mathbb R^{56}$ that realizes this schedule while minimizing contact and motion costs. The optimizer may revise a local fingering if the assigned contacts conflict. We sample the nominal trajectory as $Q=q_{0:T}$ and use it to compute both the commands $U=u_{0:T}$ for dynamics simulation and the retargeted trajectory $Q^{\mathrm{site}}$ for deployment.

\subsection{Planning and Deployment}\label{sec:III-B}

On the physical piano, a shift of a few millimeters can turn an intended strike into contact with the adjacent key. Correcting the palm position can in turn push a wrist beyond its coupled limit. PianoSpline therefore reserves room for alignment during planning (Fig.~\ref{fig:2}).

Fingering and trajectory optimization share the robot and keyboard geometry in Appendix~\ref{app:A.1}. The planner keeps the wrists inside their coupled limits and reserves clearance at key edges, near the rear cover, and beneath idle fingers. In simulation, we compensate for actuator lag by inverse filtering the nominal trajectory. At the piano, we transform the nominal palm paths using the pose of the keyboard relative to each arm. This spatial adjustment preserves finger joint motion and timing.

We check the nominal motion at 60\,Hz, simulate actuator and key dynamics at 3\,kHz, and measure physical keystrokes with USB-MIDI.

\section{Robot-Specific Fingering and Three-Tier Planning Constraints}\label{sec:IV}

A fingering can span a chord yet leave the wrist too close to a limit to reach the next one. We screen assignments in the keyboard plane, then optimize the full motion in three dimensions. Mechanical constraints and contact requirements take precedence over preferences for playing posture.

\subsection{Planar Bimanual Fingering}\label{sec:IV-A}

\begin{figure}[!t]
\centering
\figuretop
\includegraphics[width=\columnwidth]{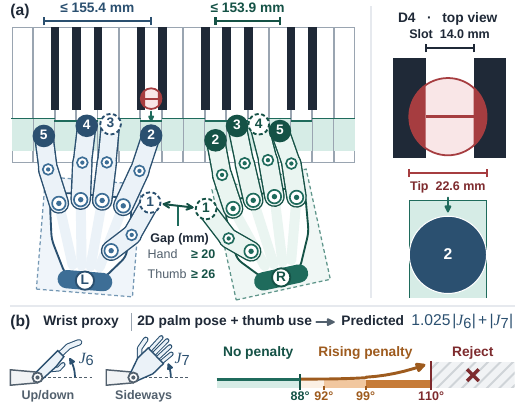}
\caption{Planar fingering and wrist screening. \textbf{(a)} A 22.6\,mm fingertip cannot fit in the 14.0\,mm slot behind D4, so the index finger plays the front of the key. Filled and dashed circles mark active and idle fingers. The arrow shows the gap between the idle thumbs. \textbf{(b)} Wrist flexion or extension reduces the available lateral deviation. The planar model estimates coupled wrist load before the full trajectory is known.}\figurelink\label{fig:3}
\end{figure}

We first check whether the score allows time to lift the fingers, repeat a note, or move the hand after a sustained chord. The planner then searches for finger assignments in a planar model of the hands and keys (Fig.~\ref{fig:3}). Appendix~\ref{app:B} gives the timing and search rules.

\textbf{Contact bands and model-derived spans.} The rear slots of white keys are narrower than the robot's fingertips, so we place white-key contacts in front of the black keys. Both hands can comfortably span at least 153.9\,mm from index to little finger. For many chords this lets the four longer fingers cover the notes without bringing the shorter thumb forward, a motion that would also tilt the wrist.

\textbf{Planar palm pose and wrist proxy.} For each assignment we optimize the palm center $(p_x,p_y)$ and yaw $\varphi$. A proxy estimates the load on the coupled wrist joints from this pose and the role of the thumb. It penalizes assignments near the wrist limit and rejects those above its cutoff. During 3D planning we evaluate the coupling directly from the joint angles at every frame (Fig.~\ref{fig:4}(b)).

\textbf{Transitions between chords.} A long sustain can leave only a fraction of the interval between onsets for a hand shift. We therefore account for the release of the last held key when estimating how fast the palm must move. If successive notes of an arpeggio fit under one hand shape, the model discounts the apparent motion between their individually optimized poses.

\textbf{Coordinating the hands.} We approximate the palms by convex polygons and the fingertips by disks. For overlapping chords, we penalize small gaps between hands and allow extra room for the thumbs. An alternating second-order beam search plans each hand in the presence of the other. Where the hands approach each other, variable neighborhood search (VNS) revises both assignments together.

\textbf{Local refingering.} If the trajectory solver finds a conflict, the planar search can change the fingers assigned to a short passage on either or both hands. Notes on either side anchor the search to the surrounding phrase. The solver tests the resulting candidates under the same 3D constraints.

\subsection{Three-Tier Constraints and Smooth Contact}\label{sec:IV-B}

\begin{figure}[!t]
\centering
\figuretop
\includegraphics[width=\columnwidth]{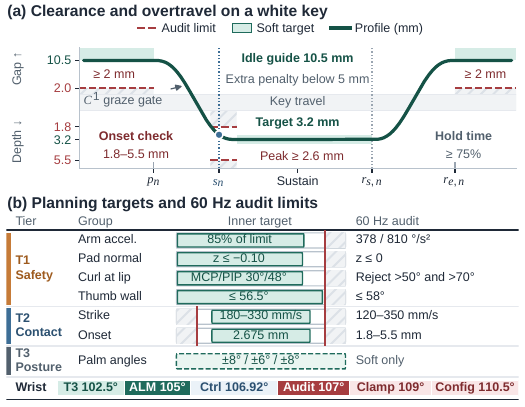}
\caption{Planning targets and audit limits. \textbf{(a)} Idle clearance is measured from the resting key surface. Overtravel is measured downward from the fully depressed surface. The onset check tests depth at the strike, and the sustain check tracks peak depth across windows. \textbf{(b)} Soft targets leave room for correction before a hard limit is reached. The wrist example separates planning thresholds, the measured firmware clamp, and the configured controller limit.}\figurelink\label{fig:4}
\end{figure}

We group the objectives into three tiers, \textbf{T1 safety, T2 contact, and T3 posture} (Fig.~\ref{fig:4}). T1 and T2 place smooth targets inside hard limits. When a violation persists, the solver can relax T3 preferences while the audit continues to enforce clearance and contact requirements. Appendix~\ref{app:C} lists the targets, weights, and audit limits.

\textbf{Soft minimum over support vertices.} Selecting the lowest vertex of a triangular mesh directly causes gradient jumps when the supporting face changes. We retain only the support vertices $\mathbf p_v$ of the fingertip mesh. We measure height along the normal $\mathbf{n}_{\mathrm{bot}}$ to the fully depressed key surface. A log-sum-exp soft minimum gives the effective pad height. Let $z_v$ denote the signed distance from a vertex to that plane and $\mathbf J_p$ the position Jacobian. The effective height and its gradient are
\begin{equation}\label{eq:1}
\begin{aligned}
\tilde{z} &= -\epsilon_s \ln \sum_v \exp(-z_v/\epsilon_s),\\
\nabla_q \tilde{z} &= \mathbf{J}_p(\tilde{\mathbf p})^\top \mathbf{n}_{\mathrm{bot}},
\end{aligned}
\end{equation}
where $\epsilon_s$ is the temperature of the soft minimum and $\tilde{\mathbf p} = \sum_v \rho_v \mathbf p_v$ is the effective point for the height gradient, with weights $\rho_v \propto \exp(-z_v/\epsilon_s)$. For the planar contact location we use a broader weighting over the same vertices (Appendix~\ref{app:C}).

\textbf{Approach and clearance.} With a white-key pitch of 23.5\,mm, a finger that descends before it is centered can brush a neighboring key. The squared residual in~\eqref{eq:C.1} penalizes lateral error as the pad approaches the surface. We also account for the part of the distal phalanx that projects beyond the contact point and can strike the slope of a black key.

\textbf{Strike speed and follow-through.} A finger can reach the target depth too slowly to trigger a note. We target downward velocity just before onset and continued travel after the strike to maintain pressure as the hand moves. For chords, we adjust the depth target to account for structural compliance. The audit checks onset depth, strike speed, and peak overtravel across the entire note, including holds that span several windows.

\textbf{Idle fingers near the key lip.} As a curled finger extends, its tip can swing down and catch the front lip of a white key. Even when the solver relaxes the posture prior, T1 penalizes curling and the audit rejects deep flexion near the lip.

\textbf{Pad orientation.} An upward-facing pad can bring the nail into contact with a key. We penalize upward rotation during motion and require the pad normals of all ten fingers to have a nonpositive vertical component throughout the music.

\subsection{Human-Inspired Arm--Hand Coordination and Calibration Margins}\label{sec:IV-C}

In a compact arpeggio, a pianist can articulate successive notes with the fingers while keeping the palm steady. A leap to another register calls for the arm to carry the hand. We encourage this division of motion through costs on hand shape, palm motion, and proximal joint motion.

\textbf{Wrist and thumb margins.} For each wrist, we compute $d_{\mathrm{wrist}}=1.025|J_6|+|J_7|$ from the joint angles. The planner discourages extreme wrist poses before the control points reach the projection boundary. For the thumb, $d_{\mathrm{MCP}}=q_{\mathrm{MCP}}+0.29\,q_{\mathrm{CMR}}$ captures how opposition limits flexion. These margins leave room for palm adjustments at deployment.

\textbf{Shoulder and elbow motion.} Even with the palm fixed, the shoulder and elbow can move in opposite directions. To discourage these swings in dense passages, we penalize elbow velocity in Cartesian space and regularize the velocities and accelerations of proximal joints.

\textbf{Palm motion.} We penalize motion along the keyboard less than motion toward the rear cover or away from the key surface. This allows lateral travel during leaps while discouraging palm oscillation during a run. We measure palm rotation relative to the reset pose with $\boldsymbol\theta_{\mathrm{palm}}=\log(R R_0^\top)^\vee$. T3 favors a comfortable range of pitch, roll, and yaw. T1 continues to penalize excessive rotation and angular speed as T3 weights decrease.

\textbf{Hand shape and idle fingers.} To encourage a pianist's arched hand shape, we use a 24-dimensional energy-based prior~\cite{diwan} trained on human piano performances~\cite{wang}. We also discourage unnecessary motion of idle fingers. Clearance is measured along the normals to white-key tops, black-key slopes, and black-key tops, with a hard minimum of 2\,mm outside the release grace period.

\section{Hardware-Grounded Receding-Horizon Spline Solver}\label{sec:V}

\begin{figure}[!t]
\centering
\figuretop
\includegraphics[width=\columnwidth]{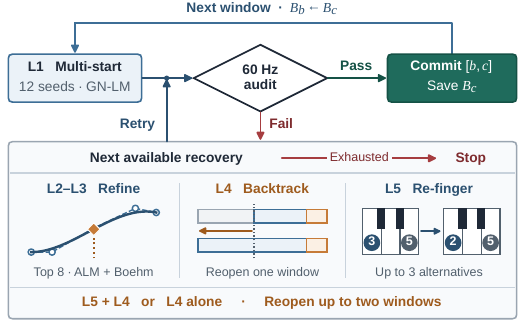}
\caption{Recovery after a failed window. L1 changes the initial pose, L2 and L3 refine the motion, L4 moves the start of a transition earlier, and L5 changes the fingers available to play it. Each branch returns to the same audit. The solver stops if the search budget is exhausted without a feasible solution.}\figurelink\label{fig:5}
\end{figure}

The most useful time to move a wrist may precede the chord that makes the move necessary. PianoSpline therefore optimizes beyond the part of the trajectory it commits. If the chosen boundary state still leaves too little time for a transition, the solver can reopen an earlier window and redistribute the motion (Fig.~\ref{fig:5}).

\subsection{Receding Windows and Clamped B-Splines}\label{sec:V-A}

\textbf{Window boundaries and sustained notes.} The contact schedule assigns each note a pre-strike $p_n$, trigger $s_n$, release onset $r_{s,n}$, and release completion $r_{e,n}$. After a silent entry from $q_0$, the scheduler groups notes by onset. When possible, the commit frame $c$ lies between the last onset of a group and the pre-strike of the next. Releases and upcoming onsets determine how far the lookahead extends beyond $c$.

At frame $b$, the incoming state $B_b=(q_b,\dot q_b^-,\mathcal H_b)$ contains joint positions, incoming velocities, and the history of key depression. A note that began before $b$ can therefore constrain the wrist until the finger releases it. We solve over $[b,\ell]$ and check every frame of this interval at 60\,Hz, including held keys at the boundary. Once the window passes, we commit only $[b,c]$ and pass $B_c$ to the next window. The remaining motion over $[c,\ell]$ provides a starting point for the next solve.

\textbf{Sparse clamped $C^2$ cubic B-splines and boundary projection.} Within $[b, \ell]$, the solver aligns knots with $b, c, \ell$ and active event frames, subject to a minimum spacing constraint. We express knot times $t_0 < \dots < t_{M-3}$ in seconds, subdivide long gaps, and assign multiplicity four to each endpoint knot. Positions, velocities, and accelerations at 60\,Hz are linear functions of the $M$ control points in $P \in \mathbb{R}^{M \times 56}$. The three maps are $Q_{b:\ell} = M_q P$, $\dot Q_{b:\ell} = M_v P$, and $\ddot Q_{b:\ell} = M_a P$, with one row per sample time. The endpoint derivative of the cubic B-spline determines the first two control points, which we fix after projection.
\begin{equation}\label{eq:2}
P_0=q_b,\qquad P_1=\Pi_\Omega\!\left(q_b+\frac{t_1-t_0}{3}\,\dot q_b^-\right).
\end{equation}

Equation~\eqref{eq:2} preserves position continuity at the join. If projection leaves the second control point unchanged, the right-hand derivative $3(P_1-P_0)/(t_1-t_0)$ equals the incoming velocity. When the candidate lies outside the feasible set, the solver first tries to shorten the initial span. Projection removes any remaining violation, which can slightly change the velocity at the join. Simple interior knots preserve $C^2$ continuity within each window. Each window has $(M-2)\times56$ free variables.

\subsection{Hardware Limits and Continuous-Time Position Guarantees}\label{sec:V-B}

Penalties or checks applied only at 60\,Hz can miss excursions beyond coupled joint limits between frames. Cubic B-spline basis functions are nonnegative and form a partition of unity, so $N_{r,3}(t) \ge 0$ and $\sum_r N_{r,3}(t) = 1$. At every instant, the curve is a convex combination of its control points. If all control points lie in the convex set of hardware limits $\Omega$, the entire trajectory satisfies $q(t) \in \Omega$~\cite{marcucci2023gcs}.

The wrist and thumb sweeps in Section~\ref{sec:VI} supply the coupled limits for planning (Fig.~\ref{fig:6}(a)). The single-frame set $\Omega \subset \mathbb{R}^{56}$ is the intersection of three types of convex constraints.
\begin{equation}\label{eq:3}
\begin{aligned}
\Omega &= \mathcal B_{56}\cap \bigcap_{h\in\{L,R\}}\mathcal W_h
          \cap \bigcap_{h\in\{L,R\}}\mathcal T_h,\\
\mathcal W_h &= \bigl\{q : |J_{6,h}|\le 56.72^\circ,\\[-2pt]
 &\qquad 1.025|J_{6,h}|+|J_{7,h}|\le 106.92^\circ\bigr\},\\
\mathcal T_h &= \bigl\{q : q_{\mathrm{MCP},h}+0.29\,q_{\mathrm{CMR},h}\le 57.92^\circ\bigr\}.
\end{aligned}
\end{equation}

In~\eqref{eq:3}, $\mathcal{B}_{56}$ is a 56-dimensional box that includes the thumb planning limits $\mathrm{DIP} \le 45.0^\circ$ and $\mathrm{MCP} \le 45.0^\circ$. Intersecting $\mathcal{W}_h$ with the box limit $|J_{7,h}|\le 90^\circ$ gives the octagon in the wrist joint plane shown in Fig.~\ref{fig:2}. The half-space $\mathcal{T}_h$ models the coupled thumb--palm limit. Since $\mathcal{W}_h$ and $\mathcal{T}_h$ act on disjoint joint pairs $(J_6, J_7)$ and $(\mathrm{MCP}, \mathrm{CMR})$, the exact 56-dimensional Euclidean projection $\Pi_\Omega(q)$ decomposes into box clipping and two closed-form planar projections. Projection bounds nominal joint positions continuously. The planner checks velocity, acceleration, collisions, and contacts at 60\,Hz.

\subsection{Window Optimization and Local Refinement}\label{sec:V-C}

PianoSpline evaluates the objective on a sparse set of frames in each window. A finger can graze a neighboring key between these samples. A 60\,Hz audit locates such violations so the solver can strengthen the corresponding penalties and, where necessary, insert knots to refine the motion of the affected joints.

\textbf{Augmented Lagrangian objective.} The sample set $\mathcal{E}$ covers knots, active events, and frames near violations. We scale distances, angles, and speeds by their physical tolerances. For the smooth T1--T3 residuals $e_{k,i}$ and normalized inequalities $a_{k,j}=\delta_{k,j}/\sigma^{\mathrm{ineq}}_j\leq 0$, Rockafellar's augmented Lagrangian method (ALM)~\cite{rockafellar1976augmented} gives, up to terms independent of $P$,
\begin{equation}\label{eq:4}
\begin{aligned}
&\mathcal{L}_{\mathrm{ALM}}(P; \nu, \beta)\\[-2pt]
&\quad = \sum_{k \in \mathcal{E}} \sum_{i} \frac{\lambda_i}{2}\!\left(\frac{e_{k,i}(q_k,\dot{q}_k,\ddot{q}_k)}{\sigma_i}\right)^{\!2} \\
&\qquad+ \sum_{k \in \mathcal{E}} \sum_{j} \frac{\beta_{k,j}}{2}\max\!\left(0,\ a_{k,j} + \frac{\nu_{k,j}}{\beta_{k,j}}\right)^{\!2},
\end{aligned}
\end{equation}
where $\sigma_i$ and $\lambda_i$ are the scale and fixed weight of each smooth residual. We minimize~\eqref{eq:4} subject to $P \in \Omega^M$ and~\eqref{eq:2}. For each inequality, the multiplier $\nu_{k,j}\geq 0$ shifts the penalty threshold to $a_{k,j}=-\nu_{k,j}/\beta_{k,j}$. Increasing $\nu_{k,j}$ makes a persistent violation more costly even at a fixed penalty coefficient $\beta_{k,j}>0$.

\textbf{Analytical gradients and pullback of the Gauss--Newton Hessian.} Each evaluation runs MuJoCo forward kinematics and collision detection once per frame $k \in \mathcal{E}$. In the same pass, we accumulate framewise gradients $(G_q,G_v,G_a)$ and positive semidefinite $56 \times 56$ Gauss--Newton Hessian blocks $(H_{qq},H_{vv},H_{aa})$. We use the same finite-difference stencils $(F_v, F_a)$ as the 60\,Hz audit for the discrete velocity and acceleration terms. Applying the chain rule gives the following pullback of the gradient and curvature to control-point space.
\begin{equation}\label{eq:5}
\begin{aligned}
g_P &= M_q^\top\bigl(G_q + F_v^\top G_{v,60} + F_a^\top G_{a,60}\bigr) \\
    &\quad + M_v^\top G_v + M_a^\top G_a, \\
H_P &= M_q^\top\bigl(H_{qq} + F_v^\top H_{v,60} F_v + F_a^\top H_{a,60} F_a\bigr) M_q \\
    &\quad + M_v^\top H_{vv} M_v + M_a^\top H_{aa} M_a,
\end{aligned}
\end{equation}

Equation~\eqref{eq:5} stacks joint vectors by frame. Each temporal operator $\mathsf S\in\{M_q,M_v,M_a,F_v,F_a\}$ denotes its extension $\mathsf S\otimes I_{56}$. The curvature blocks form block-diagonal matrices over frames. Subscript $60$ identifies terms computed with the discrete stencils. The remaining velocity and acceleration terms use spline derivatives. We freeze the variable blocks associated with $P_0,P_1$ during optimization.

\textbf{Projected step.} The inner loop uses Gauss--Newton with Levenberg--Marquardt damping (GN-LM). We stack the unlocked control coordinates in $x$ and use overbars for quantities in scaled coordinates $\bar x=D_{\mathrm{sc}}^{-1}x$. At a box bound, a coordinate enters the active set $\mathcal A$ if its negative gradient points outward~\cite{bertsekas1982projected}. On the free coordinates $\mathcal U$, the basic step $\bar d$ with damping $\mu_{\mathrm{LM}}$ satisfies
\begin{equation}\label{eq:6}
\bigl(\bar H_{\mathcal U\mathcal U}+\mu_{\mathrm{LM}}\mathrm{diag}(\bar H_{\mathcal U\mathcal U})\bigr)\bar d_{\mathcal U}=-\bar g_{\mathcal U},\qquad \bar d_{\mathcal A}=0.
\end{equation}

We solve~\eqref{eq:6} with the diagonal stabilization in Appendix~\ref{app:C.2}, add $D_{\mathrm{sc}}\bar d$ to $x$, and project each updated control point onto $\Omega$.

\textbf{Feedback from the 60\,Hz audit.} If violations persist, the ALM outer loop combines the smooth residual $a_{k,j}$ with the measured violation to obtain a dimensionless correction $\hat a_{k,j}$. Each constraint type has a minimum positive correction. For constraints requiring a stronger penalty, the updates are
\begin{equation}\label{eq:7}
\begin{aligned}
\nu_{k,j}&\leftarrow\mathrm{clip}\bigl(\nu_{k,j}+\beta_{k,j}\hat a_{k,j},\,0,\,\nu_{\max}\bigr),\\
\beta_{k,j}&\leftarrow\min\bigl(\eta_\beta\beta_{k,j},\,\beta_{\max,j}\bigr).
\end{aligned}
\end{equation}

A soft margin alone does not activate a multiplier when the corresponding check passes.

\textbf{Local refinement.} Raising the palm can help a curled finger extend without catching a key. Near a grazing contact, a clearance violation, or excessive finger curl, the solver relaxes only the palm height ceiling and vertical damping.

For violations confined to a few frames, we insert knots at those frames and the preceding lift frames. \textbf{Boehm knot insertion}~\cite{boehm} preserves the curve and keeps new control points in $\Omega$ by convex combination. The solver can then smooth local acceleration peaks by adjusting just the affected joints and the control points whose basis functions overlap the interval. Appendix~\ref{app:C.2} gives the settings.

\subsection{Window Recovery, Backtracking, and Local Refingering}\label{sec:V-D}

The first two control points in~\eqref{eq:2} fix how the hand enters the window. Local refinement cannot start a wrist motion before frame $b$. PianoSpline expands the search in five levels, \textbf{L1--L5}, testing every candidate against the same 60\,Hz audit.

\textbf{L1. Parallel multistart.} Seeds vary palm height, wrist centering, step size, and lookahead reuse. Perturbing each arm in the null space of its palm Jacobian changes the elbow pose while preserving palm pose to first order. We take the first passing seed in index order.

\textbf{L2 and L3. Local repair.} If all seeds fail, we rank them by constraint violation, breaking ties by seed index. L2 updates the multipliers for the best $K$ candidates. Where violations persist, L3 inserts knots and refines the affected joints and control points.

\textbf{L4. Backtracking.} To start a transition earlier, the solver reopens the preceding window and fits a spline to the existing motion. This initializes a joint solve across the old boundary while held notes continue to constrain the hand. In \emph{Canon in D}, a thumb contact fell outside the admissible pad region four frames after a commit. Reopening the preceding window restored feasibility (Section~\ref{sec:VII-C}).

\textbf{L5. Local refingering.} Holding one key can leave another out of reach. If L4 fails, the planar search reassigns fingers on one hand or revises both assignments to separate the hands. The solver tests alternatives in the current window and can reopen up to two earlier windows to revise both fingering and motion (Appendix~\ref{app:B.3}).

\section{System Identification, Inverse Filtering, and Spatial Retargeting}\label{sec:VI}

\begin{figure}[!t]
\centering
\figuretop
\includegraphics[width=\columnwidth]{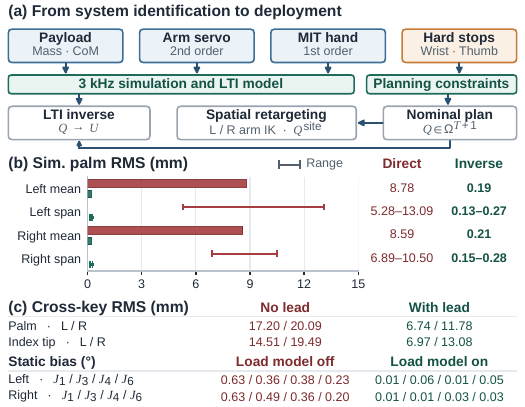}
\caption{Actuator identification and two uses of the nominal trajectory. (a) The payload, arm servo dynamics, and hand response determine the dynamics model and inverse filter kernel. Joint limits constrain planning. Simulation uses inverse-filtered commands, while on-site retargeting starts from the original trajectory. (b) Root mean square palm position errors for direct and inverse-filtered playback. For each side, we report the mean and the minimum-to-maximum range across ten pieces. (c) Cross-key motion and static load tests on hardware. The first two rows compare tracking errors with and without command lead, listing the left side first. The last two rows compare absolute static biases in four joints before and after registering the end-effector payload.}\figurelink\label{fig:6}
\end{figure}

Actuator lag changes when a finger reaches the key. Piano placement changes where it lands. Across the ten pieces in Table~\ref{tab:repertoire}, we model actuator lag in simulation and register each arm independently at the piano (Fig.~\ref{fig:6}).

\begin{table*}[!t]
\centering
\caption{Planning and nominal simulation results. Windows include entry and exit. L4 counts windows with a backtracking attempt and L5 counts those with a change of fingering. A window can count toward both.}\label{tab:repertoire}
\footnotesize
\renewcommand{\arraystretch}{1.12}
\begin{tabular*}{\textwidth}{@{\extracolsep{\fill}}llrrrrccr@{}}
\toprule
ID & Piece & Duration (s) & Notes & Black keys & Windows & L4 / L5 & Missed / extra & F1 (\%) \\
\midrule
P1 & \emph{Married Life} & 53.43 & 278 & 10 & 112 & 2 / 0 & 0 / 0 & 100.00 \\
P2 & \emph{Hateno Village} & 64.48 & 186 & 43 & 112 & 3 / 3 & 0 / 0 & 100.00 \\
P3 & \emph{The Truth That You Leave} & 89.92 & 367 & 74 & 161 & 6 / 4 & 1 / 5 & 99.19 \\
P4 & \emph{Canon in D} & 160.87 & 524 & 131 & 278 & 5 / 1 & 12 / 6 & 98.27 \\
P5 & \emph{Passacaglia} & 108.85 & 440 & 18 & 264 & 0 / 0 & 0 / 0 & 100.00 \\
P6 & \emph{Croatian Rhapsody} & 130.23 & 528 & 128 & 322 & 0 / 0 & 0 / 0 & 100.00 \\
P7 & \emph{Cornfield Chase} & 130.33 & 479 & 0 & 302 & 1 / 1 & 0 / 0 & 100.00 \\
P8 & \emph{Westworld Main Title} & 161.95 & 581 & 43 & 338 & 14 / 8 & 0 / 2 & 99.83 \\
P9 & \emph{Super Mario Bros. -- Ground Theme} & 51.65 & 173 & 15 & 95 & 0 / 0 & 0 / 3 & 99.14 \\
P10 & \emph{Merry-Go-Round of Life} & 102.65 & 339 & 46 & 198 & 0 / 0 & 2 / 1 & 99.56 \\
\bottomrule
\end{tabular*}
\end{table*}

\subsection{Actuator Models and Planning Limits}\label{sec:VI-A}

We measured the response of the loaded arms and dexterous hands to multisine excitation, frequency sweeps, and cross-key motions. Joint sweeps identified the wrist and thumb limits used in planning. Appendix~\ref{app:D} reports model parameters and separate validation trials.

\textbf{Modeling actuator dynamics.} We register the hand payload and its center of mass in the flange frame. In position mode, we model the loaded arm as a second-order servo with a $C^1$ braking profile. A first-order model with a transport delay describes the MIT impedance response of each 21-DOF hand.

For a common cross-key trajectory, we reconstructed 3D tracking errors from joint feedback using forward kinematics. With command lead, root mean square (RMS) palm position error decreased from 17.20 to 6.74\,mm on the left. The right palm error decreased from 20.09 to 11.78\,mm. RMS tracking error also fell at both index fingertips (Fig.~\ref{fig:6}(c)).

\textbf{Planning margins.} In coupled wrist sweeps, the measured response saturated at $109^\circ$. We set the audit limit at $107^\circ$ and the control-point bound slightly inside it. Thumb opposition sweeps similarly determine the coupled thumb limit in~\eqref{eq:3}. We also limit proximal joint acceleration to accommodate the arm servo response.

\subsection{Constrained Inverse Filtering in Simulation}\label{sec:VI-B}

A constant time lead for each joint compensates only for the group delay near zero frequency. It leaves high-frequency attenuation in dense passages and can push commands against coupled limits at sharp trajectory peaks. From the identified linear time-invariant (LTI) models, we extract 60\,Hz impulse response kernels consistent with the 3,000\,Hz simulation clock.
Let $\mathcal K$ denote the per-joint convolution operator. We write $Q=q_{0:T}$ and $U=u_{0:T}$, and use $\mathbf 1q_0^\top$ to repeat the initial pose at every frame. We initialize the solver with a projected time lead based on the group delay at zero frequency. We then solve the constrained LTI deconvolution problem with the \textbf{fast iterative shrinkage-thresholding algorithm (FISTA)}~\cite{beck2009fista}.
\begin{equation}\label{eq:8}
\begin{aligned}
&\min_{U\in\Omega^{T+1}}\quad
 \tfrac12\bigl\|\mathcal K(U-\mathbf 1 q_0^\top)-(Q-\mathbf 1 q_0^\top)\bigr\|_F^2\\
&\qquad+\tfrac{\gamma_v}{2}\|D_1U\|_F^2
       +\tfrac{\gamma_a}{2}\|D_2U\|_F^2,\qquad u_0=q_0 .
\end{aligned}
\end{equation}
Here $D_1, D_2$ denote the first- and second-order temporal difference operators. Each proximal update in~\eqref{eq:8} is followed by projection onto the hardware limit set via $\Pi_\Omega$, with the initial configuration held fixed. Appendix~\ref{app:D} gives the terminal conditions. We measure the RMS deviation of each simulated palm from its nominal trajectory and average over pieces (Fig.~\ref{fig:6}(b)). Across ten pieces, inverse filtering reduced this error from 8.78 to 0.19\,mm for the left palm and from 8.59 to 0.21\,mm for the right.

\subsection{Per-Arm Piano Registration and Spatial Retargeting}\label{sec:VI-C}

We estimate the pose of the same piano relative to each arm independently. Each fit uses that arm's observations of black-key front edges and white keys. For components without observations, we retain that arm's prior. We report the span of the anchors and the registration residuals for each arm.

Starting from $Q$ and the final fingering, we transform each palm path and solve IK for the seven joints of the corresponding arm. If the transform would raise a palm above its nominal path at any frame, that arm uses only horizontal translation and yaw for the entire piece. The 42 finger joint trajectories, score timing, and endpoint poses remain unchanged (Appendix~\ref{app:E}).

\section{Experimental Evaluation}\label{sec:VII}

\subsection{Evaluation Protocol and Key Trigger Criteria}\label{sec:VII-A}

\begin{figure}[!t]
\centering
\figuretop
\includegraphics[width=\columnwidth]{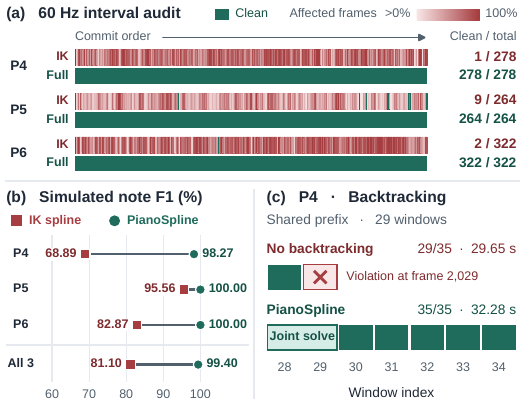}
\caption{(a) For each piece, the upper row shows the keyframe IK spline and the lower row shows PianoSpline. Each strip places equal-width intervals in commit order. Teal marks a passing interval. The intensity of red encodes the fraction of frames with a violation or collision, counting each affected frame once. The right column gives the number of passing intervals and the total. (b) The two endpoints for each piece give the simulated note-level F1 scores of the two methods. The last row pools events across all three pieces. (c) The two runs on P4 are aligned by window index. The cross marks the failed window. A block spanning two columns indicates a joint solve. The values at right give the number of windows committed out of 35 and the corresponding duration of music from the first note.}\figurelink\label{fig:7}
\end{figure}

\begin{figure}[!t]
\centering
\figuretop
\includegraphics[width=\columnwidth]{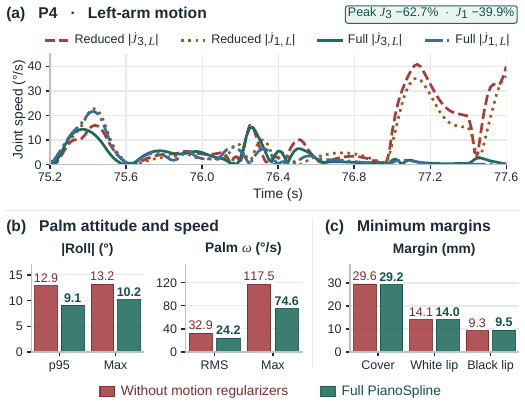}
\caption{Motion regularization on the same passage of P4. (a) Absolute left-arm joint velocities computed by forward differences between adjacent frames. (b) Roll magnitude is the absolute value of the second component of the world-frame palm rotation vector. Angular speed is the relative rotation angle between successive palm poses divided by the frame interval. Both measures pool the left and right palms. (c) Minimum clearance from the rear piano cover and minimum front-edge margins at non-thumb note onsets. The passage contains 10 white-key and 2 black-key onsets. We use the planar pad contact location to measure front-edge margins (soft weighting temperature 1.2\,mm).}\figurelink\label{fig:8}
\end{figure}

We used the same solver configuration for all ten arrangements (P1--P10), with no piece-specific training or demonstrations. We retained the input timing for all 3,895 notes. The music lasts 1,054.36\,s in total, excluding a silent entry before frame 246 in each piece. Each score supplies pitch, onset, offset, and hand assignment. P5 retains the score fingering. The planner assigns fingers for the other nine pieces, with 44 notes fixed in advance in P8. The kinematic audit and dynamics simulation use the final fingering after recovery. We hold that fingering fixed for the keyframe baseline (Fig.~\ref{fig:7}(a) and (b)) and the motion study (Fig.~\ref{fig:8}).

\textbf{Simulated key events.} We integrate the dynamics at 3\,kHz and sample key travel and velocity at 60\,Hz. A key generates a candidate event when it reaches 92\% of its full travel. It must return below 65\% before it can trigger again. Peak downward speed over the trigger frame and the two preceding frames must reach at least 60\,mm/s. Appendix~\ref{app:D} reports a separate measure of key travel.

\textbf{Onset matching.} We match simulated key events and USB-MIDI note-ons to the score on the 60\,Hz playback clock. An event can match a score note if it has the same pitch and falls within nine frames ($\pm150$\,ms) of the scheduled onset. We consider candidate pairs in order of increasing absolute onset error, using each note and each event at most once. We count matched pairs as hits ($N_{\rm TP}$), unmatched score notes as misses ($N_{\rm FN}$), and unmatched events as extra notes ($N_{\rm FP}$). The note-level F1 score is
\begin{equation}\label{eq:9}
F_1=\frac{2N_{\rm TP}}{2N_{\rm TP}+N_{\rm FN}+N_{\rm FP}} .
\end{equation}

For the ten-piece repertoire, let $N_i$ be the number of target notes in piece $i$ and $F_{1,i}$ its note-level F1. We report the weighted mean $\bar F_1=\sum_i N_i F_{1,i}/\sum_i N_i$ for nominal simulation and hardware. For the keyframe and feedforward comparisons, we pool events within each condition. P7 has no black-key targets and contributes no notes to black-key recall.

\subsection{Kinematic Audits and Continuous-Time Position Limits}\label{sec:VII-B}

\textbf{60\,Hz audit of nominal trajectories.} All 65,712 frames passed the hard kinematic checks, and all 3,895 notes met the onset and sustain criteria (Table~\ref{tab:repertoire}). PianoSpline committed 2,182 windows. At least one note was held across each of the 2,162 commit boundaries during the music. Outside the three-frame release grace period, minimum idle finger clearance was 2.016\,mm in P4. Minimum inter-arm and column clearances were 22.284 and 3.557\,mm, respectively. Peak penetration was zero between hands and 1.981\,mm on the same side, within the 2\,mm tolerance.

\begin{figure*}[!t]
\centering
\figuretop
\includegraphics[width=\textwidth]{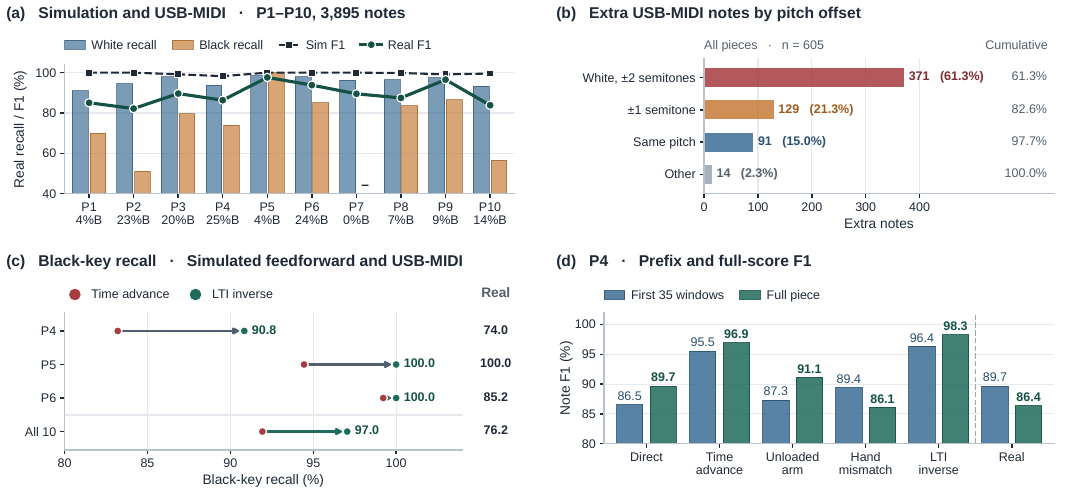}
\caption{Key events by piece in simulation and on hardware. (a) Paired bars give hardware recall on white and black keys. Dashed and solid lines show note-level F1 in nominal simulation and on hardware, respectively. The fraction of black-key targets appears below the horizontal axis. P7 has none. (b) Extra notes on hardware grouped by pitch difference from targets nearby in time. The right column gives the cumulative fraction. (c) Arrows show the change in simulated black-key recall when switching from per-joint time lead to constrained inverse filtering. The right column gives hardware recall. (d) F1 for the first 35 windows of P4 and for the complete piece, covering 70 and 524 notes, respectively. The five simulated conditions appear to the left of the dashed line. The hardware results appear to the right.}\figurelink\label{fig:9}
\end{figure*}

The audit flagged 155 note-frame instances of grazing during approach and 440 unscheduled white-key contacts. The hard limit on non-target travel is 10\% for white keys and zero for black keys. We count sounded notes separately using the trigger criteria in Section~\ref{sec:VII-A}. Fig.~\ref{fig:9}(a) compares the resulting scores with those on hardware.

\textbf{Verification of the nominal splines.} Joint backtracking merges windows, leaving 2,165 spline segments with 8 to 30 control points each. All 25,988 control points satisfied the position constraints in~\eqref{eq:3} within a tolerance of $10^{-9}$\,rad. Reconstructing the splines from their knots and control points reproduced the saved joint samples to numerical precision. Four pieces had velocity discontinuities at joins exceeding $10^{-9}$\,rad/s, with a maximum of $1.214\times10^{-3}$\,rad/s.

\textbf{Recovery and planning time.} Of the 31 windows that triggered backtracking, 14 passed with backtracking alone, 15 with local refingering in the current window, and 2 with both. The final schedule changed the assigned finger for 50 notes. Planning took a total of 296.97\,min across several machines, with 6--12 workers per run and one linear algebra thread per worker. Timing includes retries and excludes preparation and the subsequent audit.

\subsection{Keyframe Baseline and Window Recovery}\label{sec:VII-C}

\textbf{Keyframe IK baseline.} We chose P4, P5, and P6 for the contrasting demands they place on motion between keystrokes. In P4, one finger holds a key while another finger on the same hand strikes a new note. P5 pairs repeated right-hand leaps of an octave or more with left-hand arpeggios. In P6, both hands play synchronized sixteenth-note runs across black and white keys.

The comparison covers 1,492 notes. Both methods use identical initial configurations, final fingerings, timing, feedforward compensation, and audit criteria. The baseline solves inverse kinematics at successive onsets and inserts auxiliary knots at releases, other events, and within long gaps. It then fits a cubic spline with zero endpoint velocities and projects the control points. The comparison captures the combined effects of windowed optimization and recovery.

Of the 55,727 kinematic violations recorded for the baseline, 41,148 occurred between keyframes. We partitioned both trajectories at the commit boundaries of the full planner. Only 12 baseline intervals were free of both violations and collisions, compared with all 864 intervals for PianoSpline (Fig.~\ref{fig:7}(a)). Violations affected multiple passages in each of the three pieces. In nominal dynamics simulation, the number of physics steps with interpenetration between opposite sides of the robot decreased from 6,223 to zero. Extra notes decreased from 455 to 6, and pooled note-level F1 increased from 81.10\% to 99.40\%. P4 exhibited the largest gain, from 68.89\% to 98.27\% (Fig.~\ref{fig:7}(b)).

In the P4 passage in Fig.~\ref{fig:7}(c), both runs allowed local refingering and reached the same state at the end of $w_{28}$. Without backtracking, the thumb contact point fell outside the distal pad's admissible region at frame 2,029, four frames after the last commit. PianoSpline reopened $w_{28}$ at frame 1,998 and solved it jointly with $w_{29}$. The solver then completed five more windows, extending the solved passage from 29.65 to 32.28\,s.

\textbf{Wrist limits.} Over the first 35 windows of P4, the peak wrist coupling $d_{\mathrm{wrist}}$ sampled at 60\,Hz was $106.772^\circ$ with wrist projection and $106.994^\circ$ without it. Both values fell below the audit limit of $107^\circ$. With projection, all control points satisfied the planning limit of $106.92^\circ$, including those in the final lookahead segment. Without projection, two control points exceeded this limit, so their convex hull could no longer certify compliance over the entire trajectory.

\subsection{Arm--Hand Coordination and Geometric Margins}\label{sec:VII-D}

\textbf{Arm and palm motion with fixed fingering.} We fixed the history and boundary state after window $w_{121}$ in P4 (Fig.~\ref{fig:8}). Both configurations used identical fingering and hard constraints to reoptimize the next eight windows. The ablation jointly removed penalties on palm orientation, linear and angular velocity, palm oscillation, elbow velocity, and proximal joint velocity and acceleration. Both configurations passed the eight-window audit without refingering.

From 75.2 to 77.6\,s, the full configuration reduced peak speeds at left-arm joints $J_3$ and $J_1$ by 62.7\% and 39.9\%, respectively, relative to the comparison. Across both palms, the 95th percentile of absolute roll fell from $12.91^\circ$ to $9.05^\circ$ and peak angular speed fell from $117.48^\circ$/s to $74.56^\circ$/s. With the same fingering, the minimum clearance from the rear cover and the minimum front-edge margins on white and black keys each changed by less than 0.4\,mm (Fig.~\ref{fig:8}(c)).

\subsection{Dynamics, Perturbations, and Feedforward Compensation}\label{sec:VII-E}

\begin{figure}[!t]
\centering
\figuretop
\includegraphics[width=\columnwidth]{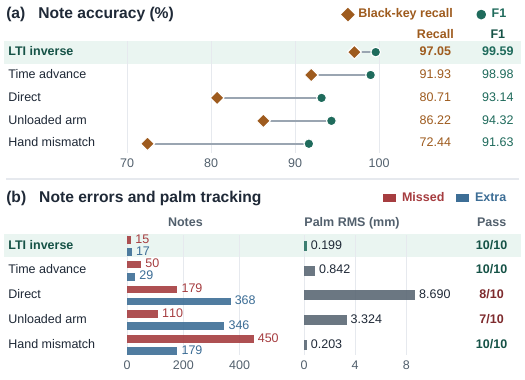}
\caption{Feedforward compensation and model mismatch on identical nominal trajectories. Each row covers all ten pieces. \textbf{(a)} Diamonds show black-key recall and circles show pooled note-level F1 across all keys. \textbf{(b)} Paired bars count missed and extra notes. The bars on the right show RMS palm position error relative to each palm's reference trajectory. We average these errors equally over pieces and hands. The last column counts pieces that passed the collision checks.}\figurelink\label{fig:10}
\end{figure}

\textbf{Nominal simulation.} With constrained inverse filtering (Fig.~\ref{fig:10}), simulated key events matched 3,880 of 3,895 target notes. The weighted mean F1 was 99.59\%. Across all notes, precision was 99.56\% and recall was 99.61\%. Of the matched notes, 3,805 lasted at least 75\% of their notated duration, the same sustain criterion used on hardware (Fig.~\ref{fig:11}(b)). All 3,387 white-key notes matched, as did 493 of 508 black-key notes. All 15 misses occurred on black keys, including 12 in P4. Of the 17 extra notes, 8 were repeated triggers of the same key.

\textbf{Perturbed simulations.} We tested five perturbations separately. Two translated the piano along $X$ by $+1.5$\,mm and $-1.5$\,mm, respectively. A third raised it by 1.5\,mm along $Z$. A fourth added 4\,ms of transport delay to both arms and both hands and multiplied the hand damping gain by 1.2. The fifth introduced a $4^\circ$ offset at the thumb metacarpophalangeal joint. We retained the original trajectories in every condition, pooled counts across the ten pieces within each condition, and averaged F1 equally over the five perturbations. The mean was 99.50\%. The servo-lag condition yielded the lowest black-key recall at 94.69\%.

\textbf{Collision checks.} Across all 60 simulations, no 3\,kHz physics step showed interpenetration between opposite sides of the robot or with support columns or non-key piano components. At 60\,Hz, minimum column and inter-arm clearances were 3.46 and 22.12\,mm, respectively. Under the two lateral perturbations, same-side penetration exceeded 2\,mm for 96 physics steps across P3 and P4, peaking at 2.327\,mm.

\textbf{System identification and feedforward ablations.} Constrained inverse filtering yielded 12 fewer extra notes than per-joint time advance (Fig.~\ref{fig:10}). Black-key recall increased by 5.12 percentage points. The time-advance baseline clips each joint independently. The inverse filter also enforces coupled wrist and thumb limits. The unloaded-arm ablation replaced only the inverse filter kernel, retaining the payload in the simulated plant. The hand-mode mismatch ablation retained the original feedforward commands but switched the simulated hands to position control. Despite comparable RMS palm position errors, black-key recall decreased to 72.44\% under hand-mode mismatch. Palm tracking accuracy alone therefore provides limited information about the reliability of key contact.

\subsection{On-Site Registration and Physical Performances}\label{sec:VII-F}

\textbf{Spatial retargeting.} The left and right arms' registration anchors spanned 141.0 and 164.5\,mm along the keyboard, with RMS fit residuals of 0.596 and 0.386\,mm, respectively. Two white keys per side provided height observations, leaving height accuracy at the keyboard ends unmeasured. For every piece, the fitted transforms would have raised each palm during part of the motion. Both arms therefore retained their nominal palm heights throughout and used horizontal translation and yaw (Fig.~\ref{fig:E.1}). Maximum model-space IK residuals relative to these targets were below $10^{-6}$\,mm in position and $10^{-6}$ degrees in orientation on both sides.

\textbf{Open-loop performance.} The 56-DOF robot played all ten pieces on the digital piano. The weighted mean F1 across pieces was 89.45\% (Fig.~\ref{fig:11}). Of 3,895 target notes, 3,636 matched the piano's USB-MIDI output. The robot missed 259 notes and played 605 extra notes, giving an overall precision of 85.73\% and recall of 93.35\%. The sustain rate was 82.82\%. Among matched notes, the median absolute onset error was 16.67\,ms and the 95th percentile was 33.33\,ms.

\begin{figure}[!t]
\centering
\figuretop
\includegraphics[width=\columnwidth]{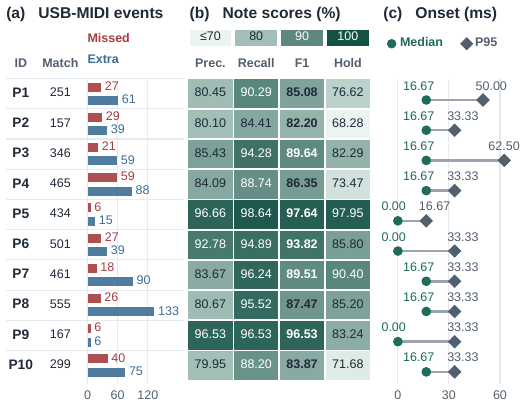}
\caption{USB-MIDI results on hardware, one piece per row. \textbf{(a)} The count beside each piece gives the number of matches. Paired bars show missed and extra notes. \textbf{(b)} Columns give precision, recall, F1, and sustain rate. A note counts toward sustain if it matches and lasts at least 75\% of its notated duration. The denominator is the number of target notes. \textbf{(c)} Circles and diamonds mark the median and 95th percentile of absolute onset error for matched notes.}\figurelink\label{fig:11}
\end{figure}

Recall reached 95.93\% on white keys and 76.18\% on black keys. Of the 605 extra notes, 500 (82.6\%) were one semitone from a target close in time or fell on a white key two semitones away (Fig.~\ref{fig:9}(b)).

\textbf{Onset tolerance.} With the same matching procedure, tightening the onset tolerance to $\pm100$\,ms yielded 3,605 matches and a weighted mean F1 of 88.70\%. At $\pm50$\,ms, 3,578 notes matched and weighted mean F1 was 88.04\%.

\newpage
\section{Discussion, Limitations, and Future Work}\label{sec:VIII}

\textbf{When should the hand start moving?} Holding a key ties the motion of one finger to the wrist long after onset. In P4, a thumb contact failed just four frames after a window boundary. Reopening the preceding window gave the arm time to reposition while the held notes still constrained the hand.

The P4 regularization experiment also shows how much freedom remains once the notes and fingering are fixed. Both solutions reached the keys, yet the arm and palm speeds differed substantially. The preference for a steady palm in compact passages gives the planner a way to choose among these motions.

\textbf{Limitations.} Planning took about 30 minutes per piece on average, too long to respond to tempo changes during a performance. We evaluated one platform. Adapting the planner to another robot would require new measurements of hand geometry, joint limits, and actuator dynamics.

The largest loss in recall occurred on black keys, from 97.05\% in nominal simulation to 76.18\% on hardware. White-key recall fell from 100\% to 95.93\%. Per-arm registration can correct a shift of the keyboard, but leaves the finger trajectories fixed. Finger deformation and differences in actuator response can therefore still change where and when the pad meets a key.

\textbf{Future work.} Tactile feedback could help correct a missed contact during a strike, while visual tracking could update the keyboard pose between passages. To reduce planning time, we could train a model to predict initial spline control points from solved passages and their analytical gradients $g_P$~\cite{mordatch,xu_shac,amos,lehellard2026sobolev}. Planning strike velocity and sustain pedal motion would give the robot more control over musical expression.

\section{Conclusion}\label{sec:IX}

PianoSpline jointly optimizes keystrokes and transitions, carrying joint states and sustained contacts from one window to the next. When a transition fails, the planner can start the arm motion earlier or assign the next note to another finger. With one solver configuration, all ten pieces passed the 60\,Hz kinematic audit. Across the ten pieces and their 3,895 target notes, weighted mean F1 reached 99.59\% in nominal dynamics simulation and 89.45\% in open-loop performance on the 56-DOF robot. Improving contact on narrow black keys could close much of the remaining recall gap.

\pdfbookmark[1]{References}{references}
\bibliographystyle{abbrvnat}
\bibliography{references}

\clearpage
\appendices
\small
\renewcommand{\thesubsection}{\thesection.\arabic{subsection}}
\renewcommand{\thesubsectiondis}{\thesubsection}
\renewcommand{\theequation}{\thesection.\arabic{equation}}
\renewcommand{\theHequation}{app.\thesection.\arabic{equation}}
\renewcommand{\theHsubsection}{app.\thesection.\arabic{subsection}}
\twocolumn[{\begin{@twocolumnfalse}
\section{Platform Specifications and Notation}\label{app:A}\setcounter{equation}{0}

\subsection{Robot and Digital Piano}\label{app:A.1}

\textbf{56-DOF bimanual platform.} Each of the two 7-DOF torque-controlled arms comprises shoulder and elbow joints $J_1$--$J_4$ and wrist joints $J_5$--$J_7$. Each of the two 21-DOF anthropomorphic hands has a 5-DOF thumb with joints $\mathrm{CMR}, \mathrm{CMP}, \mathrm{MCP}, \mathrm{PIP}, \mathrm{DIP}$ and four other fingers with 4 DOFs each. For each non-thumb finger, one knuckle axis controls abduction and adduction $\mathrm{MPR}$ and the other controls flexion and extension $\mathrm{MCP}$. The remaining joints are the proximal $\mathrm{PIP}$ and distal $\mathrm{DIP}$ interphalangeal joints. Table~\ref{tab:notation} summarizes the notation.

\textbf{Full-size 88-key digital piano and world frame.} Adjacent white keys have a center-to-center spacing of 23.5\,mm. We measured key travel at the front edge of the top surface. Travel was approximately 10.5\,mm for white keys and 7.0\,mm for black keys. The model adds 2.0\,mm to each, giving 12.5\,mm and 9.0\,mm, respectively. In the planner's world frame, $+X$ runs along the keyboard from A0 to C8. The $+Y$ axis points toward the rear cover along the keys, and $+Z$ points vertically upward.

\subsection{Notation}\label{app:A.2}
\captionof{table}{Symbols for planning, execution, and evaluation}\label{tab:notation}

{\footnotesize
\setlength{\tabcolsep}{3pt}
\renewcommand{\arraystretch}{0.98}
\begin{tabularx}{\textwidth}{@{}lYlY@{}}
\toprule
\textbf{Symbol} & \textbf{Meaning} & \textbf{Symbol} & \textbf{Meaning} \\
\midrule
$\mathcal N,n,\kappa_n,h_n,f_n$ & Score, note, key, hand, and finger index & $k,T,h$ & Frame index, final frame, and hand \\
$t_n^{\rm on},t_n^{\rm off},\Delta_n$ & Notated onset and offset times and quantized duration in frames & $p_n,s_n,r_{s,n},r_{e,n}$ & Pre-strike, trigger, start-of-release, and end-of-release frames \\
$q(t),q_k,q_0$ & Continuous joint positions, frame samples, and initial pose & $Q,U,Q^{\rm site}$ & Nominal, simulation-command, and on-site trajectory matrices \\
$w_m,b,c,\ell$ & Window $m$, start frame, commit frame, and final lookahead frame & $B_b,\mathcal H_b$ & Boundary state and sustain history \\
$P,M,t_r,N_{r,3}$ & Control-point matrix, number of control points, knot times, and cubic basis functions & $M_q,M_v,M_a,F_v,F_a$ & Position, velocity, and acceleration sampling matrices and two finite-difference stencils \\
$\Omega,\Pi_\Omega$ & Convex set of hardware joint position limits and Euclidean projection & $\mathcal B_{56},\mathcal W_h,\mathcal T_h$ & Box limits, coupled wrist limits, and coupled thumb limits \\
$e_{k,i},\sigma_i,\lambda_i$ & Smooth residual, physical scale, and base weight & $a_{k,j},\hat a_{k,j},\nu_{k,j},\beta_{k,j}$ & Dimensionless constraint residual, audit correction, dual multiplier, and penalty coefficient \\
$g_P,H_P,\mu_{\rm LM},D_{\rm sc}$ & Control-point gradient, approximate Hessian, damping, and coordinate scaling & $\mathcal E,\mathcal A,\mathcal U$ & Sampled frames, active set, and free coordinates \\
$\tilde z,\tilde{\mathbf p},\rho_v,\epsilon_s$ & Soft minimum of pad height, effective contact point, vertex weight, and temperature & $\mathbf p_v,z_v,\mathbf J_p$ & Support vertex, vertex height along the normal, and position Jacobian \\
$p_x,p_y,\varphi,\eta_h$ & Planar palm coordinates, yaw, and hand sign & $d_{\rm wrist},\hat d_{\rm wrist}$ & Actual wrist coupling measure and its planar proxy \\
$w_{\rm DIP},w_{\rm slot}$ & Fingertip width and rear slot width of a white key & $d_{\rm hand},d_{\rm thumb}$ & Overall hand clearance and thumb clearance \\
$\mathcal F_h,\pi_h$ & Active fingers and finger-to-key mapping for the current chord & $N_{\rm TP},N_{\rm FN},N_{\rm FP}$ & Counts of matched, missed, and extra notes \\
$d_{\rm MCP},\hat d_{\rm MCP}$ & Thumb coupling measure and its planar proxy & $\Delta t_{\rm on},\Delta t_{\rm move}$ & Onset interval between successive slices and time available for a hand shift \\
$R,R_0,\boldsymbol\theta_{\rm palm}$ & Palm rotation, reset rotation, and world-frame rotation vector & $D_1,D_2,\gamma_v,\gamma_a$ & Difference operators and feedforward regularization weights \\
$\mathbf x_{h,k},R_{h,k}$ & Nominal palm position and orientation & $\mathbf d_h,\boldsymbol\xi_h,\alpha_k$ & Palm translation, rotation vector, and transition weight for retargeting \\
$r,i,j$ & Spline, smooth residual, and inequality indices & $\delta_{k,j},\sigma^{\mathrm{ineq}}_j$ & Physical quantity and normalization scale for an inequality \\
$K,\mathcal K$ & Number of retained candidates and per-joint convolution operator & $\mathsf S,A_{h,k}$ & Temporal operator and per-frame palm rotation adjustment \\
\bottomrule
\end{tabularx}\par}
\vspace{.4em}\end{@twocolumnfalse}}]

\begingroup\linespread{0.97}\selectfont
\section{Timing, Bimanual Fingering, and Local Recovery}\label{app:B}\setcounter{equation}{0}

\subsection{Timing Limits, Silent Entry, and Planar Contact Bands}\label{app:B.1}

\textbf{Screening for physical timing limits.} We screen each hand's schedule in sliding windows of 5 onsets. The finger lift speed limit is $360^\circ$/s. We use a comfortable span of 153.9\,mm for the four non-thumb fingers and a 75\% sustain requirement at 60\,Hz. For passages requiring hand shifts of $\ge 5$ keys or spans $>153.9$\,mm, the hard limit is 6.0 notes/s and the comfort limit is 5.5 notes/s. The hard limit is 9.5 notes/s for passages without hand shifts and 6.0 notes/s for rapid repetitions of the same key by the same hand. We also check net palm speed between adjacent slices with no sustained notes. This check applies when the span exceeds 153.9\,mm by more than 25\,mm. The hard limit is 1,100\,mm/s and the comfort limit is 900\,mm/s. If a limit is exceeded, the screening procedure recommends a tempo scaling factor. All ten experiments used the timing of the input arrangements without further tempo scaling.

\textbf{Score quantization and separate silent entry.} At 60\,Hz, each note lasts at least 8 frames. Repeated strikes on the same key are at least 6 frames apart. Lifting clear of a released key takes at least 4 frames. The schedule must also accommodate $\lceil 0.75\Delta_n \rceil$ frames of sustain. In the first window $w_0$, both hands remain at the elevated reset pose until about 90 frames before the first pre-strike. Key travel stays at zero throughout this hold.

\textbf{Planar contact bands for all 88 keys and spans from the compiled model.} The rigid fingertip width is $w_{\mathrm{DIP}} \approx 22.6$\,mm. The rear slot of a white key between black keys has width $w_{\mathrm{slot}} \in [14.0, 18.8]$\,mm. For non-thumb fingers on white keys, the maximum depth is $y_{\max} = -26.5$\,mm. When $w_{\mathrm{slot}} < 16$\,mm, this limit tightens to $-29.5$\,mm. For a white key with front edge $y_{\rm front}$, the planar model places the thumb center between $y_{\rm front}+20$\,mm and $-33$\,mm, with a nominal position of $-45$\,mm. Appendix~\ref{app:C} gives the corresponding 3D pad margins. The left and right index-to-little-finger spans are 155.4 and 153.9\,mm at comfort and 175.7 and 174.9\,mm at full extension, respectively. Each hand's stretch cost grows gradually between its own limits and steeply beyond full extension. The robotic thumb sits 63 to 74\,mm behind the other fingers and must satisfy a pad-normal cone constraint of $\le 60^\circ$. The thumb penalty is 95.0 for a single note and 155.0 for a compact chord. The chord penalty decreases linearly to 0 as the span increases from 142 to 160\,mm and is always 0 for five-note chords.

\subsection{Single-Chord Optimization and Three-DOF Planar Palm Proxies}\label{app:B.2}

For hand $h$ with active finger set $\mathcal F_h$ and finger-to-key mapping $\pi_h : \mathcal{F}_h \to \{0,\dots,87\}$, the inner loop solves the following bound-constrained problem using L-BFGS-B.
\begin{equation}\label{eq:B.1}
\begin{aligned}
\min_{p_x,p_y,\varphi}\quad &
\sum_{f\in\mathcal F_h}\Phi_{\mathrm{reach}}(\delta x_f,\delta y_f)
 +\Phi_{\mathrm{gap}}(\pi_h)\\
&+\Phi_{\mathrm{wrist}}(p_x,p_y,\varphi)\\
&+\Phi_{\mathrm{thumb}}(\delta x_0,\delta y_0)+\Phi_{\mathrm{yaw}}(\varphi).
\end{aligned}
\end{equation}

\textbf{Symmetric proxy for the coupled wrist limits.} The shoulder bases are at $(\pm 204.5, -600.1)$\,mm. We compute the shoulder-to-palm azimuth as $\theta_{\mathrm{arm}} = \mathrm{atan2}(-(p_x - x_{\mathrm{sh}}),\, \max(50, p_y - y_{\mathrm{sh}}))$ and express all angles in degrees. We set $\eta_h=1$ for the right hand and $\eta_h=-1$ for the left. The relative inward yaw is $r_{\mathrm{in}}=-\eta_h(\varphi-\theta_{\mathrm{arm}})$ and the cross-body term is $d_{\mathrm{cross}}=\max(0,-\eta_h(p_x-x_{\mathrm{sh}})/100)$. Both hands use the same forward reach term $d_{\mathrm{depth}} = \max(0, (p_y + 165)/10)$. The predicted wrist coupling measure is $\hat{d}_{\mathrm{wrist}} = 61.0 + 0.96(r_{\mathrm{in}})_+ + 0.30(-r_{\mathrm{in}})_+ + 2.4\,d_{\mathrm{depth}} + 2.4\,d_{\mathrm{cross}} + \Delta\theta_{\mathrm{thumb}}$. The additional pitch and roll load $\Delta\theta_{\mathrm{thumb}}$ is zero when the thumb is idle or all five fingers play together. It is $8.0^\circ$ for an isolated thumb strike and $\max(8.0^\circ, 14.0^\circ \cdot \mathrm{clip}((160 - \mathrm{span})/18, 0, 1))$ for a two- to four-note chord. This lower bound accounts for the pitch load imposed by the short thumb even for wide octaves. The penalty is flat up to $88^\circ$ and rises steeply beyond $92^\circ$ and again beyond $99^\circ$. Values above $110^\circ$ are infeasible.

\textbf{Proxy for thumb coupling at the palm.} The predicted coupling measure is
\[
\begin{aligned}
\hat d_{\mathrm{MCP}}(\delta x_0,\delta y_0)
 &= 46.5 + 0.78(\delta x_0)_+ \\
 &\quad -0.30\min((-\delta x_0)_+,25)\\
 &\quad +0.45(\delta y_0)_+ .
\end{aligned}
\]
The penalty starts at $52^\circ$ and increases more steeply above $56^\circ$. We discard candidates above $62^\circ$.

\textbf{Rigid fingertip spacing and finger-dependent black-key penalties.} We subtract $w_{\mathrm{DIP}}$ from the planar distance between each pair of fingertip centers. The comfortable gap is at least 6.0\,mm, with a hard cutoff at $-1.5$\,mm. The dead zone for palm yaw is $|\varphi| \le 12^\circ$. The restoring penalty increases beyond $12^\circ$ and again beyond $20^\circ$. An idle finger whose projection enters the black-key region $y > -24$\,mm incurs an overhang penalty with weight 1.6. Assigning a closely spaced pair of white keys to the outer fingers incurs a penalty of weight 8.0 for trapping the intervening fingers. The barrier for playing a black key with the thumb is 5000. The little and ring fingers incur a duration-dependent surcharge (Table~\ref{tab:black-keys}). Let $d$ be the note duration in frames and $u=1+(25-d)/16$. For $d>40$ only the base penalty applies.

{\par\centering\footnotesize
\captionof{table}{Black-key penalties by note duration}\label{tab:black-keys}
\begin{tabular*}{\linewidth}{@{\extracolsep{\fill}}lrrr@{}}
\toprule
Finger & Base & Added, $26\le d\le40$ & Added, $d\le25$\\
\midrule
Little & 16.0 & 3.5 & $24u$\\
Ring & 3.0 & 1.5 & $10u$\\
\bottomrule
\end{tabular*}\par}

\subsection{Second-Order Transitions, Bimanual Coupling, and L5 Queries}\label{app:B.3}

\textbf{Slices and time available for a hand shift.} Let $\Delta t_{\rm on}$ denote the interval between the onsets of successive slices, with a minimum of one frame. If the last finger in the preceding slice releases before the next onset, let $g$ be the gap in seconds and set $\Delta t_{\rm move}=\min(\Delta t_{\rm on},\max(g,0.10))$. Otherwise, set $\Delta t_{\rm move}=\Delta t_{\rm on}$. All times are in seconds. If compatible arpeggiated chords can share a palm pose and their combined cost satisfies $c_{\rm union}\le c_{\rm prev}+c_{\rm curr}+40$, we multiply the apparent palm displacement and yaw change by 0.25. We omit this reduction when the thumb is involved and the palm moves more than 35\,mm along the keys.

\textbf{Large lateral leaps and rapid forward thumb motion.} When $\Delta t_{\rm move}\le 0.45$\,s, we compute the speed along each axis as $v_a=|\Delta p_a|/\max(\Delta t_{\rm move},0.10)$ for $a\in\{x,y\}$. Lateral displacements above 45\,mm with $v_x>165$\,mm/s incur a penalty of $0.075(v_x-165)^{1.35}$. Its weight rises linearly from zero at 45\,mm to full strength at 75\,mm. If the thumb is involved, longitudinal displacements above 26\,mm with $v_y>140$\,mm/s incur a penalty of $0.25(v_y-140)^{1.35}$. Its weight rises linearly to full strength between 26 and 41\,mm. The multiplier is 1 for chords and 0.35 for a thumb-under maneuver in a single-note passage.

\textbf{Second-order reversals and finger crossings.} We penalize yaw rates above $45^\circ$/s. Penalties for palm direction reversals and acceleration apply only when $\Delta t_{\rm on}<0.90$\,s. Two consecutive rapid crossings in the same direction incur an additional cost of 380 when $\Delta t_{\rm on}<0.45$\,s. For crossings between non-thumb fingers, we add $180\max(0,|f-f_{\rm prev}|-1)$ to the base cost before weighting it by the time available to change fingers. For consecutive notes played by the same finger, a gap of fewer than 6 frames incurs a short-release penalty. For gaps of 6--35 frames between different keys, we penalize lateral leaps of at least 24\,mm, with an additional cost above 140\,mm/s.

\textbf{Bimanual coupling and search parameters.} The fingertip disks used to measure clearance include both thumbs and all non-thumb fingers currently pressing keys. We shift the center of each idle thumb disk 14\,mm toward its own palm. We measure $d_{\mathrm{hand}}$ as the minimum gap between the two footprints, including palm polygons and fingertip disks. The gap $d_{\mathrm{thumb}}$ is the minimum from either thumb disk to any fingertip disk of the opposite hand. Touching or overlapping hand footprints incur a collision penalty of at least 1200. We penalize insufficient hand clearance when $d_{\mathrm{hand}} < 20$\,mm and insufficient thumb clearance when $d_{\mathrm{thumb}} < 26$\,mm. When the index finger presses a key and the thumb is idle, $d_{\mathrm{thumb}} < 18$\,mm activates a quadratic penalty for inward thumb overhang. The alternating second-order beam search uses a beam width of 36 and runs for 2 rounds. The cost of a reversal depends on the incoming motion. For otherwise identical states, the search keeps separate candidates for lateral palm velocities below $-25$\,mm/s, between $-25$ and $25$\,mm/s, and above $25$\,mm/s. Overlapping slices enter the joint VNS candidate set when $d_{\mathrm{hand}} < 28$\,mm or $d_{\mathrm{thumb}} < 36$\,mm. Each hand may have at most 3 new onsets per slice. Fingers sustaining notes remain fixed.

\textbf{Local refingering and backtracking.} L5 selects up to 12 editable notes in $(b,\ell+36]$ and locks 4 to 5 anchors on each side. Notes triggered at or before $b$ remain fixed. We run five queries in parallel.

(1) Enumerate the available fingers for a single chord.
(2) Forbid the current assignment of the note with the largest violation.
(3) Exclude combinations of thumb and fingertip assignments across slices while preserving the outer fingers of chords spanning at least 10 semitones.
(4) Refinger the approach to a chord when a preceding sustain ends within 30 frames of the target. One branch keeps the wide target chord fixed.
(5) Move the opposite hand outward when its notes overlap in time and lie within 7 semitones of the midline. Try this change alone and in combination with a change to the first hand.

Local beam searches use width 28 and return up to four candidates for a single hand or three for the opposite-hand query. We reject crossings and overlapping intervals $[p_n,r_{e,n})$ for the same finger. When a single-hand candidate costs less than 4000, we discard alternatives at or above that threshold. After merging candidates and removing duplicate assignments inside the window, we pass at most three to the trajectory solver. An assignment that reduces the violation can also be tested with deeper L4 backtracking.

\par\endgroup
\onecolumn

\section{Planning Constraints and Solver Parameters}\label{app:C}\setcounter{equation}{0}

\subsection{Three-Tier Constraints}\label{app:C.1}
\noindent Table~\ref{tab:limits} pairs the objectives used in optimization with the checks performed before committing a window.
\captionof{table}{Smooth objectives and hard audit limits at 60\,Hz}\label{tab:limits}

{\fontsize{8}{8.8}\selectfont
\setlength{\tabcolsep}{3.3pt}
\renewcommand{\arraystretch}{1}\noindent
\begin{tabularx}{\textwidth}{@{}L{.145\textwidth}Y L{.214\textwidth} L{.265\textwidth}@{}}
\toprule
\textbf{Constraint group} & \textbf{Smooth objective} & \textbf{Weights and scales} & \textbf{Hard audit limits at 60\,Hz} \\
\midrule
\multicolumn{4}{@{}l}{\textbf{T1 Safety}}\\[1pt]
Box and coupled limits & Control-point projection $\Pi_\Omega$. Soft limits on $d_{\rm wrist}$ ($105.0^\circ$), $|J_6|$ ($55.5^\circ$) and $d_{\rm MCP}$ ($56.5^\circ$). & Wrist (ALM) $\lambda=1.0$, $\sigma=2.0^\circ$. & $d_{\rm wrist}\le107.0^\circ$, $|J_6|\le56.8^\circ$.\newline Thumb $\mathrm{MCP}\le45^\circ$, $d_{\rm MCP}\le58.0^\circ$. \\
\addlinespace[3pt]
Joint velocity and acceleration & Speed target $\le 90\%$ of the limit. Acceleration penalty above $85\%$ of the limit. Persistent damping on $J_1$--$J_4$ at $(28,28,35,45)^\circ$/s and acceleration smoothing on $J_1$--$J_3$. & Proximal velocity $\lambda=0.30$.\newline Acceleration $\lambda=0.30$ for $J_1,J_2$ and $0.18$ for $J_3$. & Speed limits of 3.1416\,rad/s (arm) and 6.28\,rad/s (hand). Acceleration limits of $378^\circ/\mathrm{s}^2$ for $J_1$--$J_2$ (rated $420^\circ/\mathrm{s}^2$), $810^\circ/\mathrm{s}^2$ for $J_3$--$J_7$ and $4800^\circ/\mathrm{s}^2$ for fingers. \\
\addlinespace[3pt]
3D collisions and rear cover & Idle finger clearance of 10.5\,mm across three planes, with a steeper penalty below 5.0\,mm. To smooth contact normals, inflate the collision geometry of keys and thumbs by 3\,mm and columns by 5\,mm. Rear cover target 8.0\,mm (ALM threshold 2.0\,mm). & Rear cover $\lambda=1.8$. & Idle finger clearance $\ge 2.0$\,mm outside the three-frame release grace period. Inter-hand penetration $0$\,mm, same-side penetration $\le2.0$\,mm. Inter-arm clearance $\ge 20.0$\,mm. Column and thumb-to-palm-hull clearances $\ge 2.0$\,mm. \\
\addlinespace[3pt]
Idle finger curl and pad orientation & Idle non-thumb fingers $\mathrm{MCP}\le30^\circ$, $\mathrm{PIP}\le48^\circ$, $\mathrm{MCP}+\mathrm{PIP}\le68^\circ$. All ten pads $\mathrm{pad}_z\le-0.10$ (soft) and $\le-0.02$ (ALM), phased in over 18 frames. & Curl $\lambda=1.4$. Pad orientation $\lambda=1.8$ (soft), $5.0$ (ALM). Independent of T3 weights. & Reject $\mathrm{MCP}>50^\circ \land \mathrm{PIP}>70^\circ$ if the lowest point of an idle non-thumb fingertip has $y<y_{\rm front}+3.0$\,mm. All ten pads satisfy $\mathrm{pad}_z\le0.0$ throughout the piece. \\
\addlinespace[3pt]
Palm rotation and angular velocity & Componentwise penalties above $(18,16,20)^\circ$ for $|\boldsymbol\theta_{\rm palm}|$ and $(35,28,30)^\circ$/s for $|\boldsymbol\omega|$. & Orientation $(2.2,2.8,2.2)$. Angular velocity $(1.0,1.8,1.6)$. Independent of T3 weights. & Orientation recorded for reference. \\
\addlinespace[3pt]
Non-target keys & Clearance of 1.8\,mm on both key types, except 0.6\,mm for thumbs on white keys. & $\lambda\le16$. & Key travel $\le10\%$ on white keys and zero on black keys. \\
\midrule
\multicolumn{4}{@{}l}{\textbf{T2 Contact}}\\[1pt]
Strike depth and contact tracking & Unique support vertices from 160 directions. For non-thumb fingers on white keys, shift the 2.45\,mm onset target 30\% toward the 3.20\,mm sustain target. Add 0.30\,mm for notes of $\le 15$ frames. Allow 0.90\,mm slack at sustain troughs. & $\lambda=1.2\text{--}6.0$, $\sigma=0.8\text{--}1.0$\,mm. Height soft minimum $\epsilon_s=0.12$\,mm. Planar weighting temperature 1.2\,mm. & Within the two-frame onset window, overtravel must reach 1.8\,mm and be $\le5.5$\,mm at the first crossing. Peak overtravel $\ge2.6$\,mm for notes held across windows. Hold each note $n$ for at least $\lceil0.75\Delta_n\rceil$ frames. \\
\addlinespace[3pt]
Chord compliance & Black-key offset $+0.95$\,mm. Palm compliance 0.15\,mm/N. Offset capped at $+1.65$\,mm and total depth target at 5.05\,mm. & Assumed force per key 2.67\,N (white), 5.69\,N (black). & The same overtravel limits apply. \\
\addlinespace[3pt]
Strike speed & Downward speed in $[180,330]$\,mm/s at $s_n{-}1$ and $\ge85$\,mm/s at $s_n{+}1$. & $\lambda=0.65\text{--}0.8$. & Effective strike speed in $[120,350]$\,mm/s. \\
\addlinespace[3pt]
Key edges, ramps and grazing & Non-thumb front margins of 14.0\,mm (white) and 10.0\,mm (black). White-key rear limit 36.0\,mm. White-key thumb margins of 10.0\,mm (soft) and 15.0\,mm (nominal). DIP leading edge $\ge 6.0$\,mm from the black-key ramp. & Distal phalanx extension $\approx10.5$\,mm. Ramp $\lambda=2.0$. Approach gate $\lambda=5.0$ in~\eqref{eq:C.1}. & Thumb clearance from the white-key front edge $\ge5.0$\,mm. Pads within the usable key surface. \\
\midrule
\multicolumn{4}{@{}l}{\textbf{T3 Posture --- Soft Regularization Only}}\\[1pt]
Palm and elbow velocities & Penalize palm and elbow velocities. When the hand is active, multiply both linear and angular palm velocity weights by $1.35$. & $(\lambda,\sigma)$ for palm $X,Y,Z$ (m/s) $(0.24,0.24)$, $(0.34,0.15)$, $(0.40,0.13)$.\newline Rotation $(0.42,0.75)$\,rad/s.\newline Elbow $(0.50,0.16)$\,m/s. & \textendash \\
\addlinespace[3pt]
Palm orientation & Pitch, roll and yaw dead zones of $\pm8^\circ$, $\pm6^\circ$ and $\pm8^\circ$ in $\boldsymbol\theta_{\rm palm}=\log(R R_0^\top)^\vee$. & Weights $(1.4,1.8,1.3)$. Scales $(6^\circ,5^\circ,7^\circ)$. & \textendash \\
\addlinespace[3pt]
Idle fingers and posture prior & Damp and center idle fingers. Encourage inward thumb motion and a wrist comfort target of $102.5^\circ$. Apply a 24-dimensional hand posture prior. & Wrist $\lambda=0.18$. Energy prior $\lambda=0.16$, $\sigma=18$, $\delta_{\rm Huber}=1.5$. & \textendash \\
\bottomrule
\end{tabularx}\par}
\medskip
\noindent\textbf{Gate against grazing adjacent keys.} Let $\tilde z_{\rm rest}$ denote the effective height relative to the resting key surface and $\Delta x$ the lateral offset. Squaring the following residual gives a $C^1$ cost.
\begin{equation}\label{eq:C.1}
r_{\mathrm{gate}} = \frac{\max(0,\, z_{\mathrm{th}} - \tilde{z}_{\mathrm{rest}})}{z_{\mathrm{ramp}}} \cdot \frac{\max(0,\, |\Delta x| - x_{\mathrm{gate}})}{s_x},
\end{equation}

We set $z_{\mathrm{th}} = 4.5$\,mm, $z_{\mathrm{ramp}} = 2.5$\,mm, and $s_x = 1.5$\,mm. We use $x_{\mathrm{gate}} = 4.5$\,mm for white keys and $x_{\mathrm{gate}} = 3.0$\,mm for black keys.

\twocolumn
\begingroup\linespread{0.97}\normalsize
\subsection{Window Settings, GN-LM, ALM, and L1 Seeds}\label{app:C.2}

\textbf{Windows and splines.} During the music, the scheduler selects the last onset within the next 30 frames. If none occurs, it selects the next onset. It can group nearby notes whose pre-strikes overlap the current strike. When possible, it commits within 5 frames after the last onset in the group. The target minimum lookahead is 18 frames. Upcoming onsets or the end of the piece can shorten it. Regular knots are at least 3 frames apart, and we subdivide long gaps at a threshold of 16 frames. Subdivision of the first segment and local refinement may introduce more closely spaced knots, so $M$ varies across windows.

\textbf{GN-LM steps.} The diagonal entries of $D_{\mathrm{sc}}$ are 0.15\,rad for arm joints and 0.35\,rad for hand joints. For numerical stability in~\eqref{eq:6}, we use damping weights $\max(1,\bar H_{ii})$ and add $10^{-6}I$ to the system matrix before Cholesky factorization. After each accepted full step, we adjust $\mu_{\mathrm{LM}}$ using the ratio of actual to predicted objective reduction. The initial GN-LM solve takes at most 24 steps, with an audit every 4 steps. In active-subspace refinement, if a full step fails, we retry it at 35\% of its original length.

\textbf{ALM and local refinement.} The ALM outer loop runs for up to $5+3$ iterations with dual cap $\nu_{\max} = 40$, penalty growth factor $\eta_\beta = 1.75$, and penalty cap $\beta_{\max,j}=12\beta^{(0)}_j$. For grazing or clearance violations, we relax the upper bound on palm height within $\pm 3$ frames. The damping factor for vertical $Z$ velocity may decrease to 0.45 in that interval. Each round inserts at most 3 knots using Boehm's algorithm and includes the preceding lift frame $k{-}2$. At grazing contacts and acceleration spikes, we widen the active control-point window to $\pm 4$ frames. We switch to active-subspace refinement when the number of remaining violations is $\le 12$.

\textbf{Deterministic L1 seeds.} Table~\ref{tab:seeds} lists all 12 seeds and their probe angles. For each arm, we compute a full singular value decomposition of the $6\times7$ palm Jacobian and perturb the arm along its last right singular vector. At rank six, this vector spans the one-dimensional null space. Reuse of the preceding lookahead at shared knots requires an enabled flag, zero palm height offset and zero probe angle. Only seed 0 meets all three conditions. Seed 7 enables reuse but applies a $-2$\,mm offset. L2 and L3 retain the top $K=8$ candidates. L4 can reopen up to two preceding windows.

\par
{\centering\footnotesize
\captionof{table}{Initialization of the parallel search}\label{tab:seeds}
\renewcommand{\arraystretch}{1.0}
\setlength{\tabcolsep}{3pt}
\begin{tabular*}{\linewidth}{@{\extracolsep{\fill}}rrrrrr@{}}
\toprule
ID & \shortstack[r]{Palm height\\offset (mm)} & \shortstack[r]{Step\\scale} & \shortstack[r]{$J_6$ center\\($^\circ$)} & \shortstack[r]{Reuse\\enabled} & \shortstack[r]{Probe\\($^\circ$)} \\
\midrule
$0$ & $0$ & $1.00$ & $48$ & $1$ & $0$ \\
$1$ & $0$ & $1.00$ & $48$ & $0$ & $0$ \\
$2$ & $-4$ & $1.00$ & $48$ & $0$ & $0$ \\
$3$ & $+6$ & $1.00$ & $48$ & $0$ & $0$ \\
$4$ & $0$ & $0.85$ & $44$ & $0$ & $0$ \\
$5$ & $-8$ & $0.85$ & $46$ & $0$ & $0$ \\
$6$ & $+2$ & $0.80$ & $50$ & $0$ & $0$ \\
$7$ & $-2$ & $1.00$ & $44$ & $1$ & $0$ \\
$8$ & $0$ & $1.00$ & $48$ & $0$ & $+6$ \\
$9$ & $0$ & $1.00$ & $48$ & $0$ & $-6$ \\
$10$ & $0$ & $1.00$ & $48$ & $0$ & $+10$ \\
$11$ & $0$ & $1.00$ & $48$ & $0$ & $-10$ \\
\bottomrule
\end{tabular*}\par}

\par\endgroup

\begin{figure*}[!t]
\setcounter{figure}{0}
\renewcommand{\thefigure}{E.\arabic{figure}}
\renewcommand{\theHfigure}{app.E.\arabic{figure}}
\centering
\figuretop
\includegraphics[width=\textwidth]{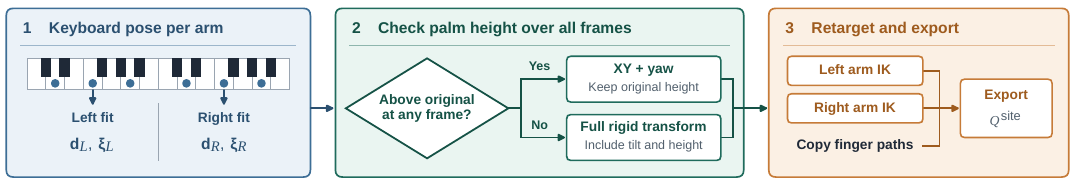}
\caption{Each arm independently estimates the pose of the same keyboard. If a candidate transform raises the palm in any frame, that side retains only horizontal translation and yaw throughout the trajectory. We combine the two arm IK solutions with the original finger joint trajectories and export them on the original timeline.}\figurelink\label{fig:E.1}
\end{figure*}

\section{Hardware Identification and Dynamics Simulation}\label{app:D}\setcounter{equation}{0}

\textbf{Arm payload and mechanical response.} Five multisine trials with the hands mounted yielded 88,557 telemetry frames across both arms. Each hand assembly, including its adapter, weighs 1.06\,kg. The left and right centers of mass in flange coordinates are $(2.5,7.8,104.4)$\,mm and $(3.7,-9.6,108.1)$\,mm, respectively. The position servo model for the loaded arms has a transmission delay of 16\,ms. In joint order from $J_1$ to $J_7$, the natural angular frequencies are $[25,23,29.5,27.5,27.5,27,27]$\,rad/s and the damping ratios are $[0.78,0.86,0.72,0.72,0.74,0.73,0.74]$. The braking acceleration limits are $[420,440,900,900,1200,1200,1200]$ $^\circ$/s$^2$. We identified the first two limits from large-leap trials and used the model settings for the remaining five joints.

\textbf{Static load bias.} We toggled end-effector payload compensation while keeping the joint impedance gains fixed. We analyzed the 0.50\,s interval of constant commands immediately before multisine excitation, with 462 frames of feedback from both arms per condition. Fig.~\ref{fig:6}(c) reports the absolute value of the mean difference between the motor encoder angle and the commanded angle.

\textbf{Dexterous hand response.} Seven trials yielded 29,718 telemetry frames per hand. In MIT impedance mode, the transmission delay is 18\,ms and the first-order time constant is $\tau_{\mathrm{hand}}=\bigl[2+490\,k_d/\min(k_p,6)\bigr]$\,ms. With $k_p=6$ and $k_d=0.3$, the multisine trial yielded a time constant of 27.7\,ms, compared with the model prediction of 26.5\,ms. The overall tracking lag across the 21 joints of each hand was 50\,ms for both hands.

\textbf{Cross-key validation.} Each index finger moved back and forth across the keys at two speeds. The 717-frame reference trajectories were identical frame by frame under both conditions. With compensation enabled, the arm and finger commands were advanced by 81.8\,ms and 46.1\,ms, respectively. Fig.~\ref{fig:6}(c) compares 3D positions over the entire trajectory using the original frame indices. Index fingertip error includes contributions from both the arm and the hand.

\textbf{Wrist limits.} In position mode, we performed 4 single-axis sweeps and 8 coupled sweeps per arm. We recorded 30,079 frames for the left arm and 30,152 for the right. For each sweep, we averaged motor encoder readings over the final 12 frames to estimate the endpoint. Both wrists saturated at $|J_6|=58.5^\circ$ and $|J_7|=88.5^\circ$ in single-axis sweeps. Across the 16 coupled sweeps, terminal commands ranged from $110.0^\circ$ to $110.5^\circ$, while feedback consistently settled at $d_{\mathrm{wrist}}=109^\circ$. The controller limit of $110.5^\circ$ exceeded the measured limit by $1.5^\circ$. The per-frame audit limit of $107^\circ$ was $2^\circ$ below the measured limit.

\textbf{Thumb coupling limits.} With both hands clear of the keyboard, we fixed the opposition angle $q_{\mathrm{CMR}}$ at $40^\circ$, $55^\circ$, and $70^\circ$ in turn. At each setting, we slowly swept $q_{\mathrm{MCP}}$ on each hand from $10^\circ$ to $52^\circ$ and back. Linear fits to the boundary of interference with the base of the palm gave $q_{\mathrm{MCP}}+0.29\,q_{\mathrm{CMR}}=62.1^\circ$ for the left hand and $q_{\mathrm{MCP}}+0.24\,q_{\mathrm{CMR}}=63.1^\circ$ for the right.

\textbf{Validation on a held-out piece.} On a held-out trajectory lasting 41.1\,s, we operated the unloaded arms under joint impedance control and recorded 2,468 frames per arm. For the hand tests, we fixed the arms, set $k_p=3$ and $k_d=0.3$, sampled every other frame to obtain 1,234 frames per hand, and pooled all five fingertips. We estimated lag by minimizing the mean squared joint tracking error. The left and right arms lagged by 53 and 54\,ms, respectively. The left and right hands lagged by 73 and 71\,ms, respectively.

\textbf{Model prediction errors.} We compared predicted 3D positions with those reconstructed from joint feedback on the original timeline. The RMS position errors of the left and right palms were 2.87 and 2.63\,mm, with 95th percentiles of 5.04 and 4.53\,mm, respectively. For the fingertips of the left and right hands, the corresponding RMS errors were 1.06 and 0.81\,mm, with 95th percentiles of 1.66 and 1.41\,mm.

\textbf{FISTA inverse filtering.} The impulse response kernel at 60\,Hz spans frames zero through 28. We append 8 frames at the final value and run 120 iterations. We use regularization weights $\gamma_a=0.015$ and $\gamma_v=0.002$ and a step size of $1/(1.4+4\gamma_v+16\gamma_a)$. The tracking weight on the appended segment is 0.25 times that on the original trajectory. We use the extension only during optimization and return commands of the original length.

\textbf{Key travel in nominal simulation.} For each target note, we measure peak key travel from three frames before the scheduled trigger through release completion. Of the 3,895 targets, 3,894 reached at least 70\% of full travel and 3,892 reached at least 90\%. This depth check imposes no requirement on strike speed, key reset, or one-to-one onset matching.

\section{On-Site Spatial Retargeting}\label{app:E}\setcounter{equation}{0}

\subsection{Independent Registration and Smooth Transitions}\label{app:E.1}

With the keyboard fixed, we independently estimate its pose relative to each arm base (Fig.~\ref{fig:E.1}). For each side, we retain the raw observations, priors from that side, and fit residuals. In the model, we apply the inverse transform to the corresponding base. For retargeting, let $\mathbf d_h,\boldsymbol\xi_h$ denote the translation and rotation vectors applied to that palm in the planning frame. We compute the transition weight from the time elapsed since the start of the trajectory and the time remaining until its end.
\begin{equation}\label{eq:E.1}
\begin{aligned}
\tau_k&=\min\!\left(1,\frac{k}{60\,t_{\rm in}},\frac{T-k}{60\,t_{\rm out}}\right),\\
\alpha_k&=10\tau_k^3-15\tau_k^4+6\tau_k^5 .
\end{aligned}
\end{equation}

The entry and exit durations are $t_{\rm in}=0.6$\,s and $t_{\rm out}=0.2$\,s, respectively. We apply the full rigid transform in the middle of the trajectory.

\newpage
Let $[\cdot]_\times$ denote the skew-symmetric matrix operator and $\mathbf x_{h,k},R_{h,k}$ the original palm position and orientation. The candidate transform gives
\begin{equation}\label{eq:E.2}
\begin{aligned}
A_{h,k}&=\exp\!\left(\alpha_k[\boldsymbol\xi_h]_\times\right),\\
\mathbf x^*_{h,k}&=A_{h,k}\mathbf x_{h,k}+\alpha_k\mathbf d_h,\\
R^*_{h,k}&=A_{h,k}R_{h,k}.
\end{aligned}
\end{equation}

\subsection{Trajectory-Wide Palm Height Limits and Independent IK}\label{app:E.2}

For each side, we compute
\[
\Delta z_h^{\max}=\max_k \mathbf e_z^\top(\mathbf x^*_{h,k}-\mathbf x_{h,k})
\]
over the entire trajectory, including both transitions. If $\Delta z_h^{\max}>10^{-12}$\,m, we flag a height estimation anomaly for that side and record the original peak and its frame index. The tolerance accounts only for floating-point error. For that side, we discard vertical translation and tilt throughout the trajectory, retaining horizontal translation and the yaw angle $\psi_h$ extracted from the full rotation matrix. We recompute~\eqref{eq:E.2} with
\[
\mathbf d_h'=(d_{h,x},d_{h,y},0)^\top,\qquad
\boldsymbol\xi_h'=\psi_h\mathbf e_z
\]
and preserve the original palm height at every frame. If no frame requires lifting the palm, we retain the valid downward adjustment and tilt.

Starting from the original solution, we adjust only the 7 joints of each arm to track its selected target. For a side with an identity transform, we copy every joint value unchanged. We report position and orientation errors relative to the selected target separately for each side, alongside the original registration residuals.

\subsection{Export and On-Site Execution}\label{app:E.3}

We export $Q^{\mathrm{site}}=q^{\mathrm{site}}_{0:T}$ with the final fingering, all 42 original finger joint trajectories, the initial and final poses, and the original frame order and timestamps. During open-loop playback, arm and finger commands lead the reference by 81.8 and 46.1\,ms, respectively, with smooth transitions over the first and last 0.5\,s. Runtime safeguards and automatic return to the home pose remain enabled.

\end{document}